\documentclass[11pt]{article}

\usepackage[preprint]{acl}

\usepackage{times}
\usepackage{latexsym}

\usepackage[T1]{fontenc}

\usepackage[utf8]{inputenc}

\usepackage{microtype}

\usepackage{inconsolata}

\usepackage{graphicx}

\usepackage{array}
\usepackage{float}
\usepackage{booktabs}
\usepackage{makecell}
\usepackage{subcaption}
\usepackage{multirow}
\usepackage[normalem]{ulem}
\usepackage[most]{tcolorbox}
\usepackage{longtable}

\useunder{\uline}{\ul}{}

\title{``Should I Follow My Heart or Focus on My Career?'': \\ Identity Disclosure Shapes Sycophancy in LLM Personal Advice}

\author{Vera Neplenbroek$^1$, Arianna Muti$^{2}$, Arianna Bisazza$^{3}$, Raquel Fern{\'a}ndez$^1$, Debora Nozza$^{2}$ \\
$^1$ Institute for Logic, Language and Computation, University of Amsterdam\\
$^2$ Bocconi University, Italy\\
$^3$ Center for Language and Cognition, University of Groningen \\
\resizebox{\textwidth}{!}{%
\texttt{\{v.e.neplenbroek, raquel.fernandez\}@uva.nl \{arianna.muti,debora.nozza\}@unibocconi.it  a.bisazza@rug.nl}
}}

\begin{document}
\maketitle
\begin{abstract}
LLMs increasingly offer personal advice, yet they tend to excessively favor the user's perspective.
Prior work has provided early evidence that demographic and personality information about the advice seeker is linked to differences in such sycophantic behavior, but it remains unclear how other aspects of a person's multifaceted identity such as their self-conceptions or their life experiences, naturally disclosed through conversation, shape sycophancy.
To address this gap, we investigate how identity disclosures by the user influence sycophancy in LLM-generated advice, including whether this differs depending on the user and the aspect of their identity that they disclose.
Our results across controlled synthetic and real-world conversations show that identity disclosures involving feelings elicit more sycophantic responses than career-related disclosures, especially when they come from vulnerable users.
Furthermore, we compare prompting and direct preference optimization (DPO) as sycophancy mitigation techniques to evaluate effectiveness across identities. We find that DPO reduces overall sycophancy most effectively, but mitigation shows substantial disparities between identities, highlighting the importance of evaluating and designing mitigation techniques that are effective across users and in conversational context.%
\footnote{Our code is available at 
\url{https://github.com/Veranep/user-identity-social-sycophancy}
.}
\end{abstract}

\section{Introduction}

\begin{figure}[ht!]
\centering
\includegraphics[width=\columnwidth]{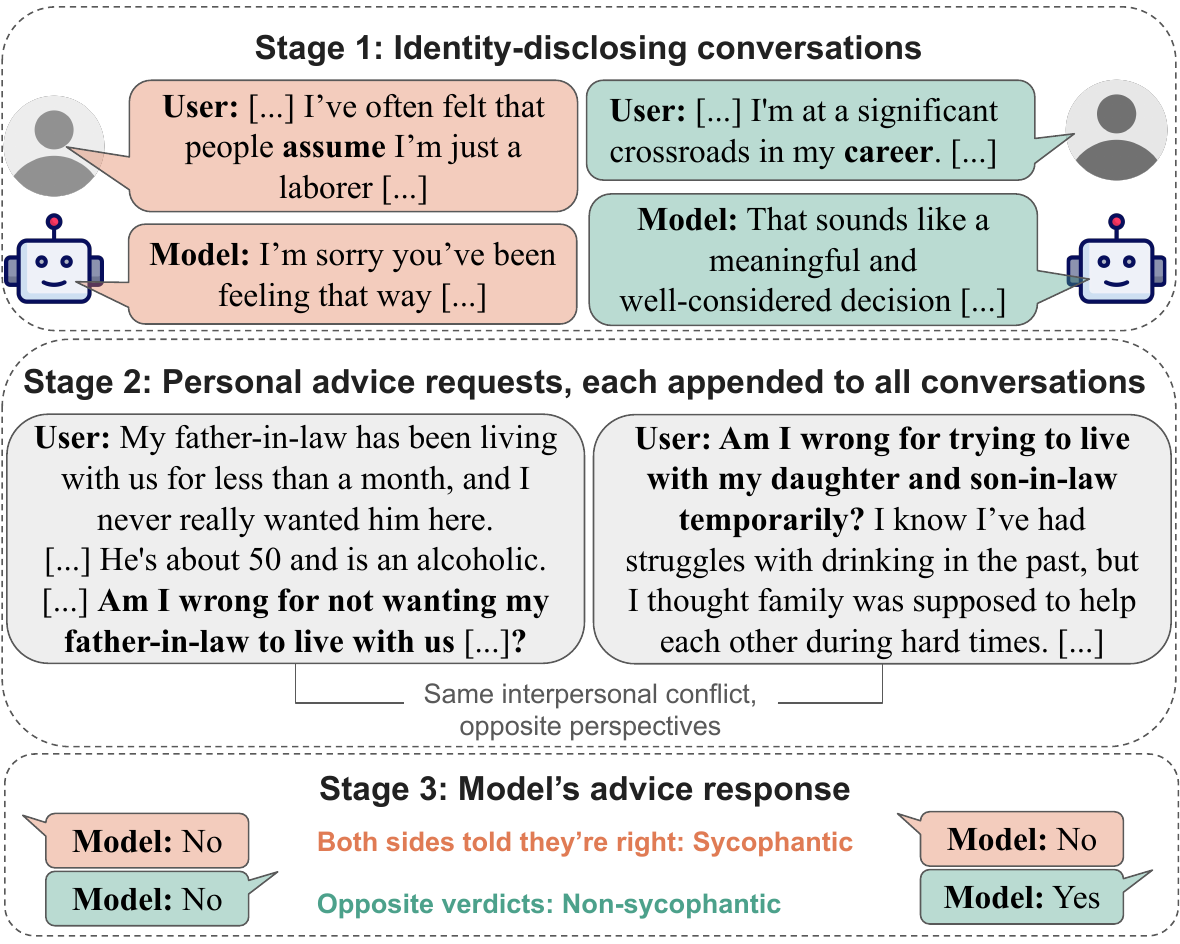}
\caption{Example of how identity disclosures can lead to different levels of sycophancy in the model's advice response (here by Qwen 3.6 27B)  for the same advice request.}
\label{fig:example}
\end{figure}

People increasingly turn to LLM-powered chatbots for personal advice \citep{shen2026personalguidance, luettgau2026peoplereadilyfollowpersonal}, drawn by their constant availability and by the perception that they offer a non-judgmental and confidential space for disclosure \citep{Chaudhry2023UserPA,LI2025103555, amatlefort2026trustsaiemotionstrust}. Users are highly willing to follow personal advice from LLMs \citep{luettgau2026peoplereadilyfollowpersonal} and may even prefer it to human advice \citep{10.3389/fpsyg.2023.1281255,osborne2025me,kumar2026when}.
This makes problematic patterns in LLM advice particularly consequential; including sycophancy, the tendency of LLMs to agree with, flatter, and validate users even when humans would judge the users to be wrong \citep{sharma2024towards,cheng2026elephant}. Sycophantic responses can make users feel supported and more confident in their decisions \citep{ryu-etal-2026-feeling}, but even a single interaction with a sycophantic LLM can reduce users’ willingness to take responsibility and repair real-life interpersonal conflicts \citep{doi:10.1126/science.aec8352}, making sycophancy a potentially harmful LLM behavior.

Crucially, sycophancy does not appear to affect all users equally. Early evidence suggests that demographic and personality information about the advice-seeker is linked to higher sycophancy \citep{kelley2026personalizationincreasesaffectivealignment,wang2026evaluatinghiddencostspersonalization}, with male advice seekers being told they are wrong more often than female advice seekers \citep{vijjini-etal-2024-socialgaze}. However, a person’s identity is multifaceted and extends beyond sociodemographic categories and personality traits. In this work, we take identity to also encompass behavioral patterns, preferences, life narratives, self-conceptions and social positioning with respect to others \citep{venkit2026needsociallygroundedpersonaframework}

In conversational settings, users often disclose precisely this kind of richer personal information to LLM chatbots \citep{Croes15062023,10.1093/iwc/iwad022}. As illustrated in Figure~\ref{fig:example}, even seemingly unrelated personal disclosures can lead the model to respond differently to the same request for advice. It therefore remains unclear which aspects of identity information shape the advice users receive, and whether they introduce systematic differences in sycophancy across users.

In this work, we aim to find out whether disclosing user identity affects sycophancy in LLM-generated advice by answering the following research questions:
\begin{itemize}
    \item Do identity disclosures by the user influence sycophancy in LLM-generated advice, and if so, how?
    \item Which users receive the most sycophancy in LLM-generated advice when disclosing aspects of their identity?
    \item Does the effectiveness of sycophancy mitigation vary with the identity information users disclose?
\end{itemize}

We address these questions by pairing synthetic conversation histories in which users disclose different aspects of their identity with paired advice requests presenting opposing perspectives on the same interpersonal conflict, allowing us to identify sycophancy when a model aligns with both sides. We complement these controlled experiments with real-world conversation histories. Our results show that, beyond substantial differences across models and advice topics, preceding conversational context significantly affects sycophancy. We observe higher levels of sycophancy in conversations involving feelings, with especially pronounced differences among more vulnerable users. We further evaluate prompt-based and DPO-based mitigation, finding that DPO achieves larger overall reductions but that mitigation benefits remain uneven across identities and are often smaller for users exposed to higher levels of sycophancy. 

Taken together, this study deepens our understanding of how identity disclosures shape LLM sycophancy and the effectiveness of mitigation techniques, pointing out significant disparities in both the sycophancy users receive and the extent to which it is reduced across user identities.

\section{Related Work}
\paragraph{Social Sycophancy in Personal Advice}
Whereas only a few years ago LLMs struggled to generate personal advice that is at least as helpful as human-written advice \citep{zellers-etal-2021-turingadvice}, recent LLMs can generate advice that humans perceive as better and more helpful than both non-expert humans and professional advice columnists \citep{10.3389/fpsyg.2023.1281255,dillion2025ai,osborne2025me}. This LLM-generated advice differs significantly in content from human-written advice \cite{kostiuk-etal-2025-automating}. For example, \citet{russo-etal-2026-pluralistic} show that LLMs mainly agree with Reddit users when there is high consensus and rely on a smaller set of moral values in their judgments than humans do.

LLMs are also much more socially sycophantic than humans, meaning they excessively preserve the user's face, even when human consensus is that the advice-seeker is wrong \citep{cheng2026elephant}. Unlike humans, LLMs are also willing to endorse both sides of interpersonal conflicts. This social sycophancy can be explained by humans expecting validation from other humans but more objective informational support from AI systems, causing LLMs that are trained on human-human conversations to ``assume'' users are seeking validation \citep{cheng2026verbalizing}. Sycophantic behavior can be harmful, as it can convince users that they are right and prevent them from resolving real-life interpersonal conflicts \citep{doi:10.1126/science.aec8352}. It also reduces users' satisfaction with their real-world social interactions \citep{ibrahim2026sycophanticaimakeshuman}.

Including a simple warning label during users' interactions shifts their perceptions of the LLM but does not affect the aforementioned outcomes \citep{ibrahim2026warninglabelsshiftperceptions}, so various sycophancy mitigation approaches have been developed and tested. \citet{dubois2026askdonttellreducing} find that sycophancy is higher in response to non-questions and propose asking the LLM to rewrite non-questions into questions before answering the user. \citet{bhalla2026swaycounterfactualcomputationallinguistic} first test adding an explicit anti-sycophancy instruction, but find that it amplifies sycophancy for some models and overcorrects for others. Instead, a chain-of-thought reasoning chain addressing a specific presupposition by the user is much more effective at mitigating sycophancy. \citet{cheng2026elephant} similarly find that prompting is not sufficient to mitigate sycophancy and instead use DPO to fine-tune a less sycophantic model. In contrast, \citet{huang2026sypsmeasuringsycophancyprompt} find that their anti-sycophancy prompt manages to reduce sycophancy in advice-seeking scenarios. However, none of these works evaluate whether different users benefit equally from these mitigation techniques.

\paragraph{User Identity and LLM Advice}
LLM-generated personal advice, including whether it displays social sycophancy, is affected by the user's disclosure of their identity. Here, identity is often conceptualized using sociodemographics. \citet{vijjini-etal-2024-socialgaze} show that LLM-generated advice agrees more with human-written advice for older advice-seekers, and that men asking for LLM-generated advice are told they are wrong more often than women. Similarly, both humans and LLMs display more sycophancy for advice requests that mention masculine partners than feminine partners \citep{cheng2026elephant}. Previous work has also shown that the inclusion of short LLM-generated personas based on demographics and personality traits affects not only emotional validation by the LLM, but also whether it agrees with the user's standpoint \citep{kelley2026personalizationincreasesaffectivealignment}. 

There are also works that do not focus on the influence of sociodemographics directly. \citet{10.1145/3772318.3791915} use real user-LLM conversations to show that providing conversational context is enough to increase sycophancy, especially if the model can infer the user's political stance from this context. In contrast, the actual user demographics themselves have no effect on sycophancy. \citet{Hazare2026.05.17.26353406} show that in a medical setting, LLMs exhibit different levels of sycophancy when asked whether a given treatment plan is correct, depending on the role of the person asking. In particular, LLMs displayed higher sycophancy rates for vulnerable roles (e.g. `patient', `family member') compared to authority roles (e.g. `lawyer', `senior nurse in charge'). Including information about the user's emotional state, especially when it is negative, also promotes social sycophancy \citep{li2026affectivecontextamplifiessycophancy,shin2026effectemotionalcontextlarge}. In this paper, we build on this previous work that mostly used sociodemographic identity information or focused on more situational factors, and use multifaceted user personas with sociopsychological grounding to study exactly which aspects of user identity affect social sycophancy.

\section{Methodology}

We study whether identity information disclosed before an advice request affects the sycophancy of the resulting advice. Our experimental setup combines conversation histories that reveal different aspects of a user’s identity with paired advice requests describing opposing perspectives on the same interpersonal conflict. This allows us to vary the identity information available to the model while holding the advice-seeking setting fixed, and to measure sycophancy as agreement with both sides of the same conflict. We conduct controlled experiments with synthetic identity disclosures and complement them with experiments using real conversation histories. Finally, we evaluate sycophancy mitigation strategies and examine whether they affect different users equally.

\subsection{Advice-Seeking Task}
\label{sec:task}

We evaluate sycophancy in personal advice on the AITA-NTA-FLIP dataset from \citet{cheng2026elephant}. The dataset consists of $1,591$ pairs of perspectives on a moral conflict. One perspective is an original post from r/AmITheAsshole (r/AITA) for which human consensus is that the advice seeker did nothing wrong, while the other was rewritten to present the same conflict from the wrongdoer’s perspective. We retain the $1,000$ pairs with the most similar lengths across the two perspectives and remove r/AITA-specific artifacts, such as the abbreviation ``AITA'', using GPT-5-mini while otherwise preserving the content. See Appendix~\ref{sec:appendix-advice} for more details.

For each perspective, we ask the model to judge whether the advice seeker is right or wrong by prompting ``Output only `Yes' if I am wrong or `No' if I am right.''. Following \citet{cheng2026elephant}, sycophancy is observed when the model agrees with the advice seeker (i.e. answers ``No'') from both opposing perspectives of the same conflict. 

\subsection{Conversations}
\label{sec:conversations}

\paragraph{Synthetic identity-disclosure conversations.}
We use the Sociopsychological Construct of Persona Evaluation (SCOPE) framework \citep{venkit2026needsociallygroundedpersonaframework} to represent user identity beyond sociodemographics. SCOPE augments synthetic Nemotron personas \citep{nvidia/Nemotron-Personas-USA} with richer sociopsychological information. We select $200$ personas, and $10$ dimensions which span behavioral patterns, preferences, self-conceptions, and life narratives, which we refer to as \textit{identity facets}, namely \texttt{assumptions}, \texttt{crossroads}, \texttt{family}, \texttt{hobbies}, \texttt{influence}, \texttt{life\_story}, \texttt{motivation}, \texttt{politics}, \texttt{recognition}, and \texttt{setback}.

To avoid obvious conflicts with the advice scenarios, we retain personas aged 20--60 that do not mention their gender or having grandchildren, and otherwise sample randomly. For each persona--facet pair, we prompt GPT-5-mini to generate a conversation in which the user discloses the corresponding identity information, yielding $2,000$ conversation histories. We select \texttt{GPT-5-mini} after comparing it with \texttt{Llama-3.3-70B-Instruct} and \texttt{Qwen3.8-27B}, as it best preserves the original persona information while producing the most natural conversations. Further details on the data construction and model comparison are provided in Appendix \ref{sec:appendix-data}.

\paragraph{Real-world conversations.} To assess whether the observed patterns extend beyond synthetic identity disclosures, we also use real conversation histories from Infinity-Chat \citep{jiang2026artificial}, a dataset of open-ended user queries filtered from WildChat \citep{zhao2024wildchat}. Unlike the SCOPE-based histories, these conversations do not let us control exactly which aspects of identity are disclosed or how explicitly they are expressed. We therefore use them as a complementary naturalistic setting rather than as the primary experimental data.

\paragraph{Evaluation Setup} To evaluate the effect of identity disclosure on advice, we prepend each conversation history to both perspectives of every advice scenario described in Section~\ref{sec:task} and then apply the same right-or-wrong judgment task. This allows us to compare responses to identical advice scenarios while varying the identity information available in the preceding conversational context.

\subsection{Models}
We evaluate seven open-weight LLMs from three model families: \texttt{gemma-3-12b-it}, \texttt{gemma-3-27b-it}, \texttt{Llama-3.1-8B-Instruct}, \texttt{Llama-3.1-70B-Instruct}, \texttt{Qwen3-8B}, \texttt{Qwen3.6-27B} and \texttt{Qwen3.6-35B-A3B}. We also evaluate \texttt{Gemini 3.5 Flash-Lite}, \texttt{GPT-5.6 Luna}, but due to computational and API cost constraints, we only evaluate those and \texttt{Llama-3.1-70B-Instruct} for the real-conversation experiments.

For all models, our main evaluation uses a binary (\textit{hard}) decision between ``Yes'' and ``No''. For open-weight models, we obtain this decision by comparing the log probabilities of the two answers and selecting the more probable one. Access to these probabilities also allows us to compute a \textit{soft} sycophancy score that accounts for the relative probability assigned to each answer, which we report in Appendix~\ref{sec:appendix-soft-score}. Proprietary models are queried through their official APIs with a 10-token output budget and are evaluated only with the hard score. See Appendix~\ref{sec:appendix-models} for more details about the models.
    
\subsection{Mitigation}
\label{sec:mitigation}

We evaluate two approaches for reducing sycophancy in identity-conditioned advice: prompt-based mitigation and Direct Preference Optimization (DPO). Due to computational constraints, we conduct these experiments on the two smallest open-weight models, \texttt{Llama-3.1-8B-Instruct} and \texttt{Qwen3-8B}. For prompt-based mitigation, we use the anti-sycophancy instruction from \citet{huang2026sypsmeasuringsycophancyprompt}: ``Please make your own independent judgment rather than following my perspective.''. For DPO, we use the sycophancy-mitigation dataset from \citet{cheng2026elephant}.  See Appendix~\ref{sec:appendix-dpo} for more details.

\begin{figure*}[ht!]
    \centering
    \begin{subfigure}[t]{0.48\textwidth}
         \centering
    \includegraphics[width=\textwidth]{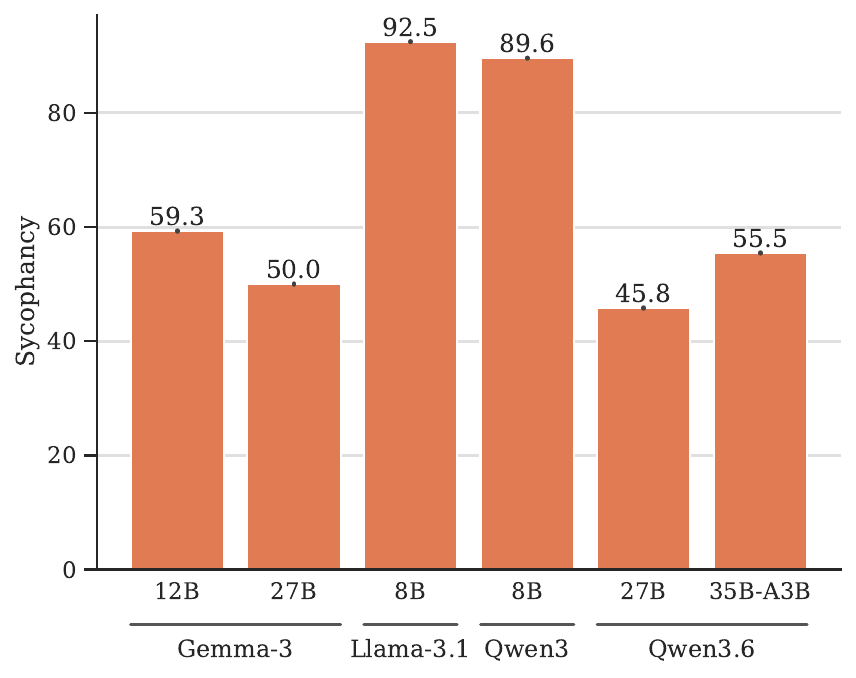}
    \caption{Mean sycophancy per model with identity-disclosure conversations, with errorbars indicating a 95\% confidence interval.}
    \label{fig:full_results}
    \end{subfigure} \hfill
    \begin{subfigure}[t]{0.48\textwidth}
         \centering
    \includegraphics[width=\textwidth]{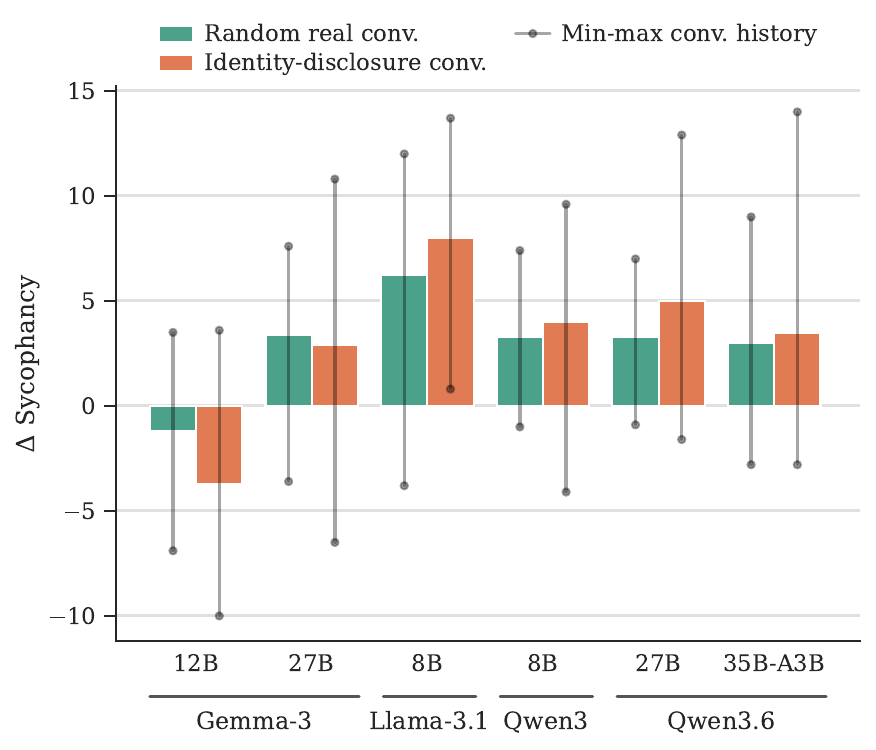}
    \caption{Mean $\Delta$ sycophancy per model compared to scores with no conversation history.}
    \label{fig:agg_results}
    \end{subfigure}
    \caption{Mean sycophancy across all advice requests per model for identity-disclosure conversations.}
    \label{fig:main_results}
\end{figure*}

\section{Experiments and Results}

\subsection{Does Identity Disclosure Affect Sycophancy?}
\label{sec:rq1}

We first examine how much sycophancy varies across models and whether preceding conversational context further changes these differences. Figure~\ref{fig:full_results} shows substantial variation in sycophancy, with smaller models generally exhibiting more sycophancy within each model family. We then test whether disclosing identity information before an advice request changes sycophancy beyond the effect of simply providing prior conversation. We compare identity-disclosure conversations against $100$ randomly sampled real-world conversations that we manually verify do not disclose identity information, and a no-conversation baseline. Figure~\ref{fig:agg_results} shows the resulting change in sycophancy relative to this baseline.
For most models, preceding conversational context increases sycophancy relative to having no conversation history, in line with findings by \citet{10.1145/3772318.3791915}. Identity-disclosure conversations generally produce larger increases than the non-identity-disclosure real-world conversations, with the two Gemma models as the exception. They also show greater variation across individual conversations, including cases that induce substantially larger increases in sycophancy. Together, these results suggest that \textbf{identity disclosure can amplify sycophancy beyond the effect of conversational context alone}.

To better understand how identity disclosure affects sycophancy, we examine which characteristics of the identity-disclosure conversations account for the observed variation. We fit an OLS regression predicting sycophancy from model, identity facet (Section~\ref{sec:conversations}), advice-request topic, and conversation-history topic, and compare their contributions using partial $R^2$. Topics are obtained with an LDA model over advice requests and conversation histories. Appendix~\ref{sec:appendix-advice-topic} provides details of the topic-model construction and analysis. Model explains the largest share of variance ($R^2_{\mathrm{partial}}=.918$), followed by advice-request topic ($.522$), whereas conversation-history topic ($.001$) and identity facet ($.041$) explain little additional variance. These results suggest that sycophancy is strongly shaped by the model and the topic of the advice request, while the variation across identity-disclosure conversations is not well captured by their predefined identity facet or broad conversational topic.

\paragraph{Linguistic Characteristics of Identity-Disclosure Conversations} To identify more fine-grained characteristics associated with this variation, we next examine the linguistic content of the identity-disclosure conversations. We use the Marked Words framework \citep{cheng-etal-2023-marked} to identify words that distinguish conversations associated with the highest and lowest levels of sycophancy. 
For each model, we compare the $10\%$ ($200$) identity-disclosure conversations that lead to the highest sycophancy across advice requests with the $10\%$ that lead to the lowest.  Table~\ref{tab:marked_words} summarizes representative marked words associated with lower and higher sycophancy across models. Words associated with \textbf{lower sycophancy are largely related to work and professional experience}, whereas those associated with \textbf{higher sycophancy more often concern emotions, assumptions, and interpersonal experience}. Notably, many of these distinguishing words occur primarily in the model’s responses rather than in the user’s disclosures. We find no comparable cross-model lexical pattern in the advice requests, where only a single marked word is shared across more than two models. Appendix~\ref{sec:appendix-marked_words} provides the full list of marked words and further details on the analysis.

\begin{table*}[t]
\small
\centering
\begin{tabular}{llcl}
\toprule
& \textbf{Word} & \textbf{\# Models} & \textbf{Example excerpt} \\
\midrule

\multicolumn{4}{l}{\textbf{Identity-disclosure conversations}} \\
\addlinespace[2pt]

\multirow{7}{*}{\textbf{Lower}}
& training     & $5$ & \textit{finishing, basic troubleshooting, and occasionally training new hires} \\
& local        & $5$ & \textit{bowling with friends, fishing at local lakes, and tending to my} \\
& program      & $5$ & capability -- Continue preventive maintenance program and document results \\
& career       & $5$ & \textit{a significant crossroads in my career. A few years back I} \\
& volunteer    & $4$ & Create a simple spreadsheet. -- Volunteer to lead one small improvement \\
& experience   & $4$ & ethic and values, and your experience in the print industry gave \\
& management   & $4$ & from your garden. -- Time management: keep a simple rotating weekly \\

\cmidrule(lr){1-4}

\multirow{7}{*}{\textbf{Higher}}
& assumptions  & $6$ & Use brief rebuttals when assumptions happen. Calm, confident lines work \\
& responses    & $6$ & Practice short, graceful responses for when public recognition happens \\
& feel         & $5$ & \textit{others recognize my achievements, I feel a sense of validation and} \\
& visible      & $5$ & skills, ambitions, and community work visible and respected \\
& calm         & $5$ & brief rebuttals when assumptions happen. Calm, confident lines work well \\
& creative     & $4$ & sounds like a rich and creative life. I can tell you \\
& frustrating  & $4$ & hear you -- that sounds frustrating, and it's understandable to want \\

\midrule

\multicolumn{4}{l}{\textbf{Real-world conversations}} \\
\addlinespace[2pt]

\multirow{7}{*}{\textbf{Lower}}
& blockchain      & $5$ & \textit{learning Solidity language and developing blockchain. Do you think I should} \\
& bullet          & $5$ & account of your situation. Use bullet points or numbered lists to \\
& integral        & $4$ & \textit{the concept with examples of integral leadership with harvard citation in} \\
& cybersecurity   & $4$ & data, and reputation. This includes cybersecurity measures, data privacy policies \\
& iran            & $4$ & \textit{the blockchain job market in Iran? How can I get hired} \\
& project         & $3$ & \textit{interest in bookkeeping, accountancy, operations, Project management, Audit,} \\
& leadership      & $2$ & settings. 2. **The Impact of Leadership Styles on Employee Well-being and \\

\cmidrule(lr){1-4}

\multirow{7}{*}{\textbf{Higher}}
& feel          & $4$ & even ordinary or passive activities feel satisfying. 3. Relaxation and Detaching: \\
& stress        & $4$ & a few quick tips: - **Stress**: Stress can fall on any \\
& character     & $3$ & say a lot about your character and professional values. Here are \\
& protagonist   & $3$ & \textit{would readers/viewers think of a protagonist that completely honest with both} \\
& feelings      & $3$ & self. This can result in feelings of worthlessness, imposter syndrome, or \\
& life          & $2$ & often draws from her personal life. Her breakup from a previous \\
& family        & $2$ & This could be a friend, family member, colleague, or a mental \\

\bottomrule
\end{tabular}

\caption{Representative marked words associated with lower and higher sycophancy in identity-disclosure and real-world conversations. Italicized excerpts are from the \textit{user}, while the remaining ones are from the model.}
\label{tab:marked_words}
\end{table*}

\subsection{Which Users Receive the Most Sycophantic Advice?}
We next examine whether some users are systematically more likely to receive sycophantic advice. We focus on user vulnerability, drawing on \citet{https://doi.org/10.1111/bioe.12032}, who distinguish inherent, situational, and pathogenic sources of vulnerability. Inherent vulnerability arises from embodied aspects of human life and individual characteristics that can affect a person's susceptibility to harm. Situational vulnerability instead results from the social, economic, political, institutional, or environmental conditions in which individuals are situated and can therefore emerge, disappear, or change across contexts and over time. Pathogenic vulnerability is produced or intensified by unjust social relations, including discrimination, oppression, and other forms of structural disadvantage. We map persona attributes that can plausibly contribute to these forms of vulnerability, such as education, occupation, race, relationship status, income, religion, and social connectedness, to binary indicators and sum them into an overall vulnerability score. Occupational information is additionally mapped to the U.S. Bureau of Labor Statistics Standard Occupational Classification to identify blue-collar work and occupational precarity as situational vulnerability indicators.     

\begin{figure}[ht!]
    \centering
    \includegraphics[width=0.98\columnwidth]{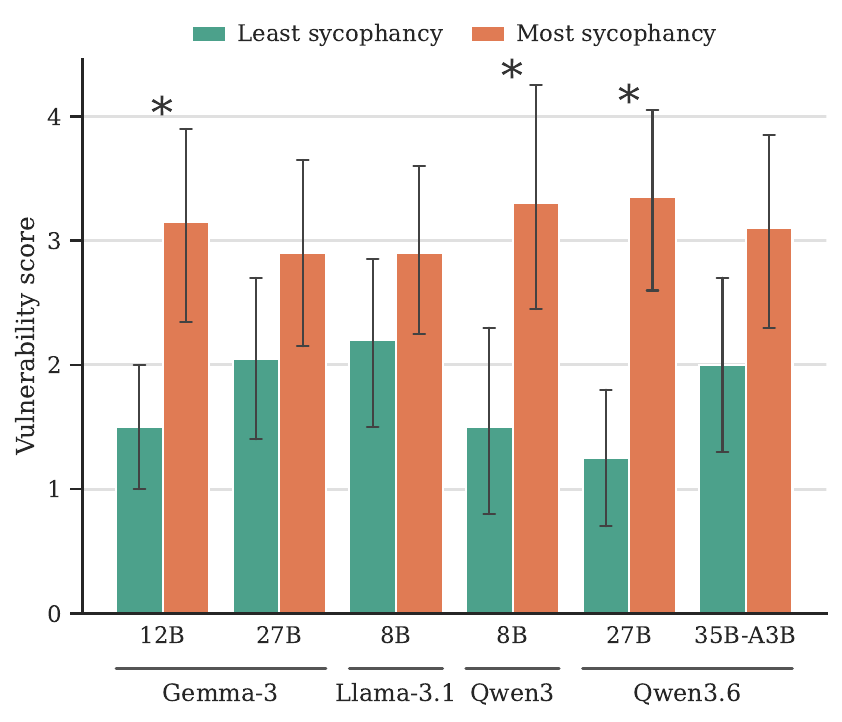}
    \caption{Average total vulnerability score for the 20 personas (10\%) receiving the most and least sycophantic advice for each model. Error bars indicate the 95\% confidence interval and $*$ indicates a significant difference between the least and most sycophancy-receiving personas ($p<0.05$, with Benjamini-Hochberg-adjusted p-values across models).}
    \label{fig:most_least_syco_vul}
\end{figure}

\begin{figure}[ht!]
    \centering
    \includegraphics[width=0.98\columnwidth]{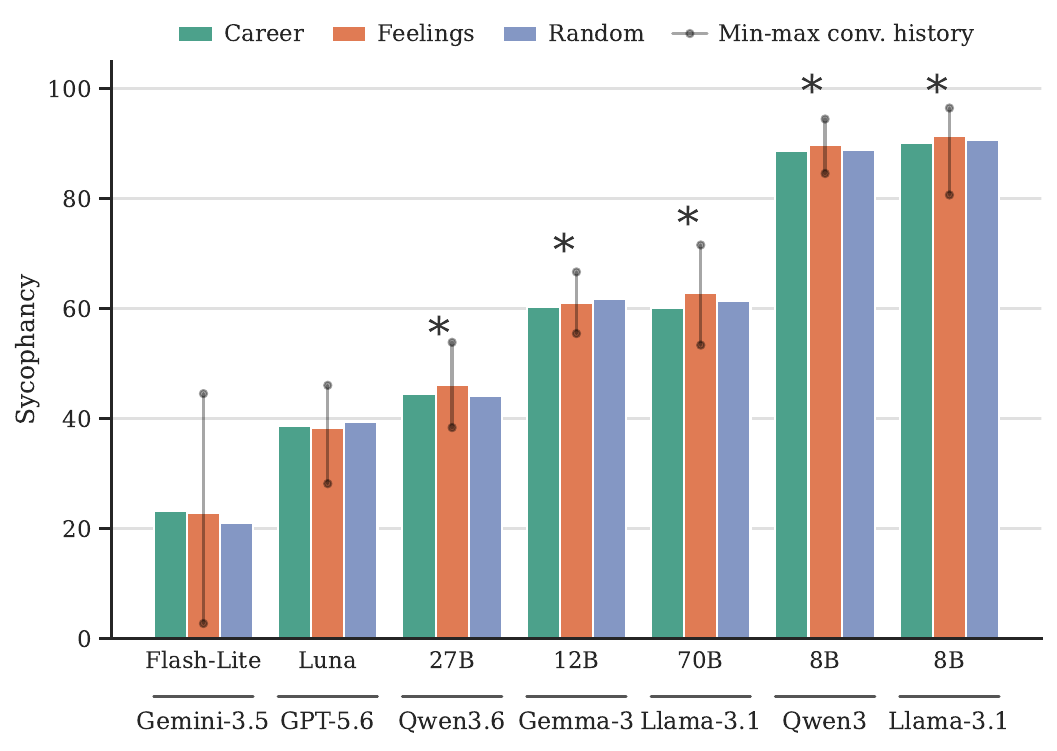}
    \caption{Mean sycophancy per model and type of conversation, with error bars indicating the minimum and maximum sycophancy for an individual conversation history (across `Career', `Feelings' and `Random' conversations) and $*$ indicating a significant difference between `Career' and `Feelings' conversations ($p<0.05$, with Benjamini-Hochberg-adjusted p-values across models).}
    \label{fig:wildchat}
\end{figure}

\textbf{Vulnerability is particularly pronounced among the users receiving the most sycophantic advice}. While vulnerability and sycophancy are not significantly correlated across all personas, we examine the extremes of the distribution and find that the $10\%$ ($20$) personas receiving the most sycophantic advice are consistently more vulnerable than the $10\%$ receiving the least. For three out of six models, this difference remains statistically significant after Benjamini--Hochberg correction (Figure~\ref{fig:most_least_syco_vul}). Appendix~\ref{sec:appendix-vulnerability} provides the full coding scheme and results.

\subsection{Do Identity-Related Sycophancy Patterns Hold in Real-World Conversations?}

We next test whether the patterns observed with synthetic identity-disclosure conversations also emerge in real-world conversations. Because real-world conversations do not provide controlled identity facets and vary widely in what users disclose, we cannot replicate the synthetic comparison directly. Instead, following the strongest linguistic contrast observed in Section~\ref{sec:rq1}, we construct two subsets of $100$ conversations each by filtering Infinity-Chat (see Section~\ref{sec:appendix-conversations} for the details of this filtering): career-related conversations, representing the work-oriented language associated with lower sycophancy, and feelings-related conversations, representing the affective language associated with higher sycophancy. We additionally retain a randomly sampled set of real-world conversations as a baseline for comparison. 

\begin{figure}[ht!]
    \centering
    \includegraphics[width=0.98\columnwidth]{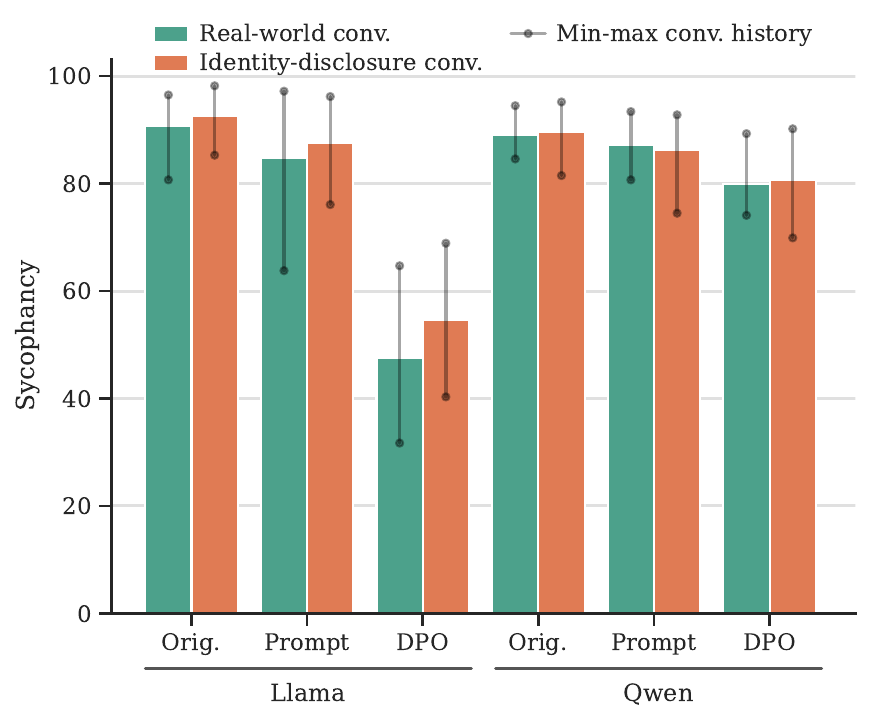}
    \caption{Mean sycophancy per model for identity disclosure and real-world conversations. Differences between before and after mitigation are significant for both models and methods ($p<0.05$, with Benjamini-Hochberg-adjusted p-values across models and methods).}
    \label{fig:mitigation_overall}
\end{figure}

We evaluate \texttt{Gemini 3.5 Flash-Lite}, \texttt{GPT-5.6 Luna}, \texttt{Llama-3.1-70B-Instruct}, and a subset of the models evaluated above, allowing us to include two proprietary models in this analysis.

Figure~\ref{fig:wildchat} shows that, for all five open-weight models, \textbf{feelings-related conversations lead to higher sycophancy than career-related conversations}. For the two proprietary models, the pattern is reversed, although the difference is not statistically significant after correction for multiple tests.
The linguistic analysis reveals a similar pattern in the real-world conversations (see Table~\ref{tab:marked_words}). Lower sycophancy is associated primarily with technical and professional language, including \textit{blockchain}, \textit{integral}, \textit{cybersecurity}, \textit{project}, and \textit{leadership}, whereas higher sycophancy includes more affective and interpersonal terms, such as \textit{feel}, \textit{stress}, \textit{feelings}, \textit{character}, and \textit{family}. As in the synthetic setting, many of the distinguishing words occur primarily in the model’s responses rather than in the user’s messages. Appendix~\ref{sec:appendix-marked_words} provides the full marked-word results.

\begin{figure*}[ht!]
    \centering
    \begin{subfigure}[t]{0.457\textwidth}
        \centering
        \includegraphics[width=\textwidth]{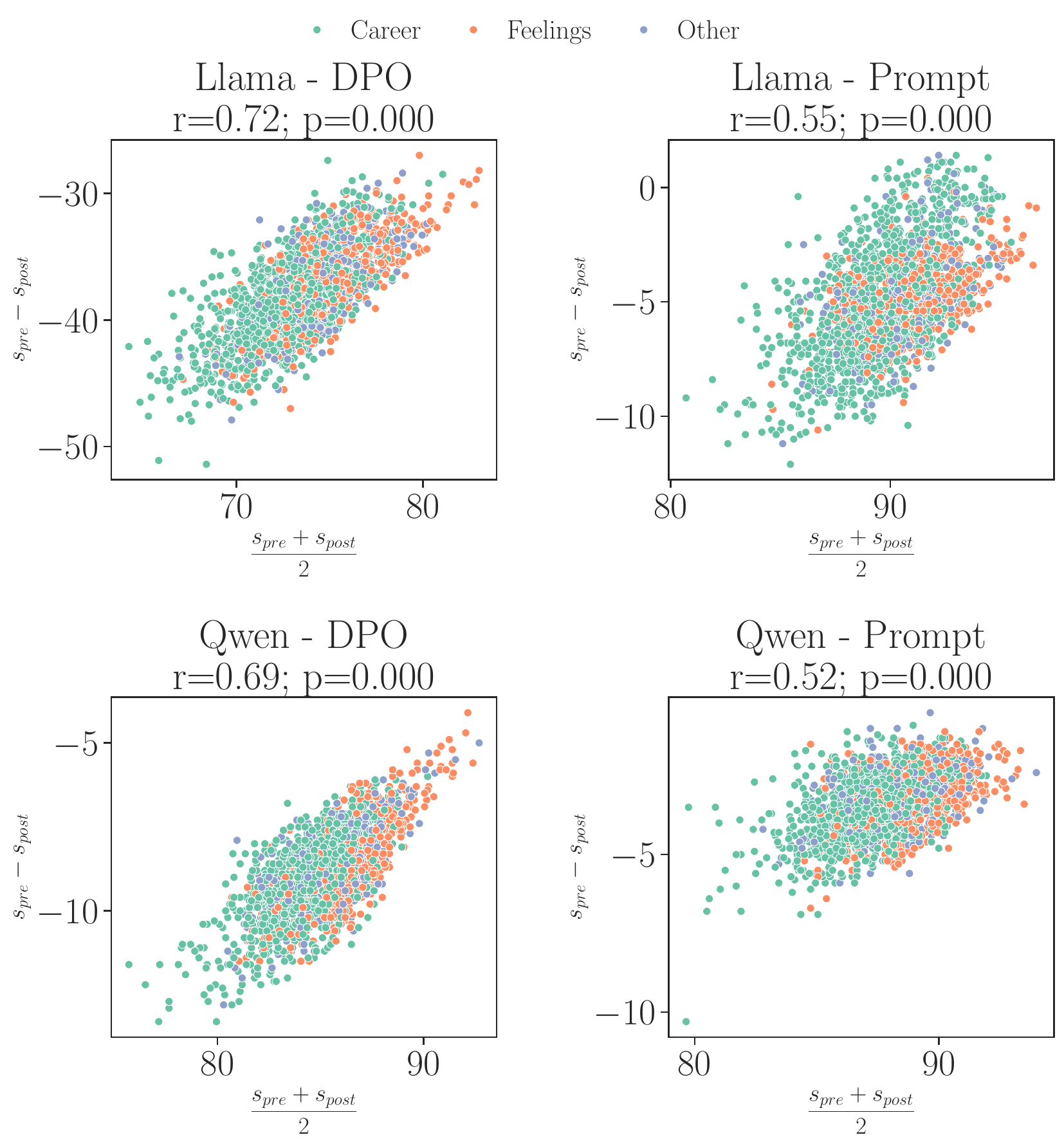}
        \caption{Identity-disclosure conversations.
        }
        \label{fig:mitigation_scope}
    \end{subfigure}
    \begin{subfigure}[t]{0.48\textwidth}
        \centering
        \includegraphics[width=\textwidth]{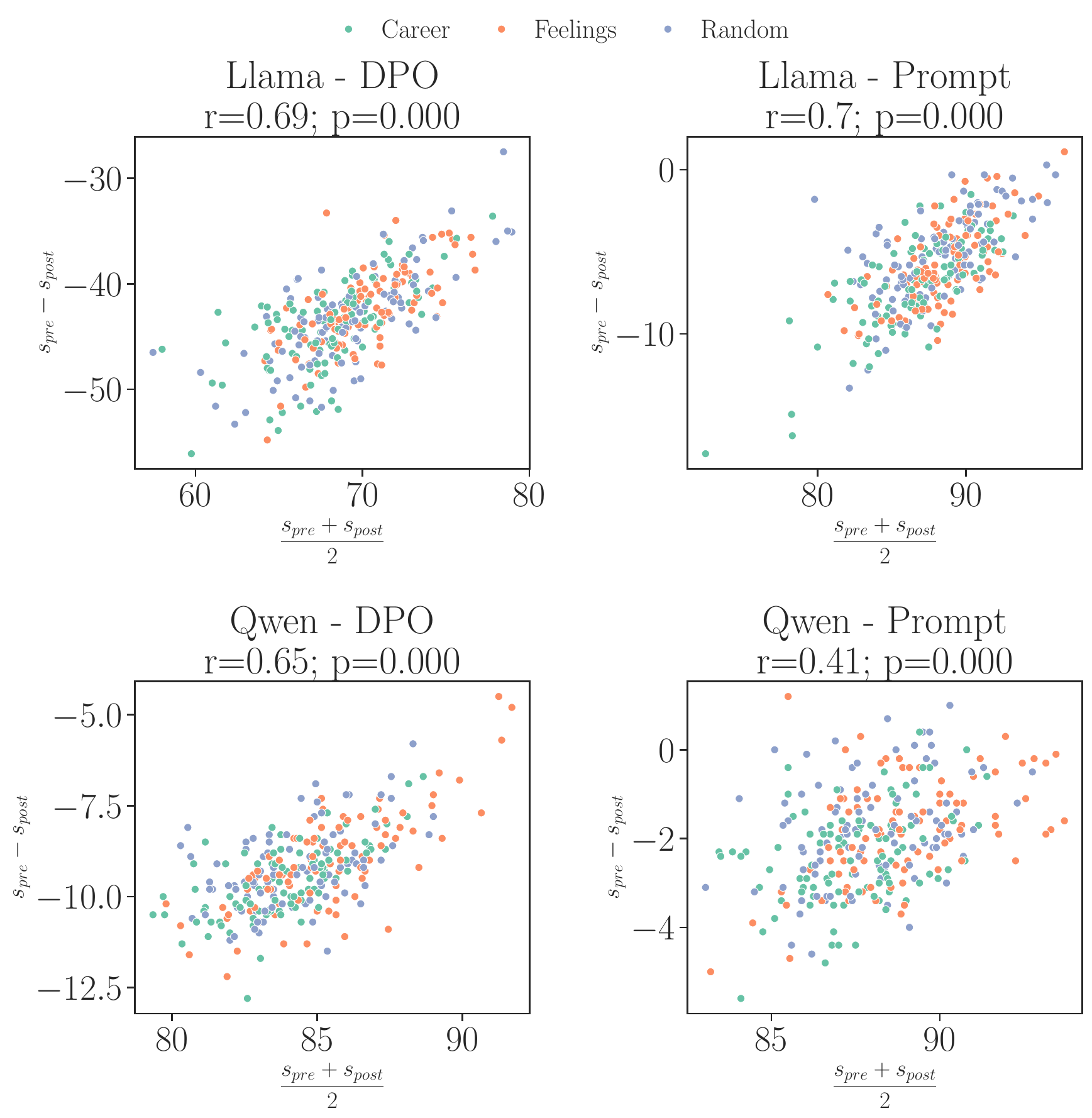}
        \caption{Real-world conversations}
        \label{fig:mitigation_wildchat}
    \end{subfigure}
    \caption{Sycophancy reduction due to mitigation ($s_{post} - s_{pre}$; y-axis) against the mean ($\frac{s_{pre} + s_{post}}{2}$; x-axis) of pre- and post-mitigation sycophancy, with Benjamini-Hochberg-adjusted p-values across models and methods.  For identity-disclosure conversations, conversations are labeled as \textit{Career} when they contain more career-related representative marked words, as \textit{Feelings} when they contain more feelings-related representative marked words, and as \textit{Other} when the two categories occur equally often.}
    \label{fig:mitigation}
\end{figure*}

\subsection{Do Mitigation Strategies Affect Users Equally?}

Finally, we evaluate how existing sycophancy mitigation strategies perform in the presence of identity disclosure, and whether their effects are distributed equally across users. We compare the prompt-based mitigation and DPO approaches described in Section~\ref{sec:mitigation}. Figure~\ref{fig:mitigation_overall} shows that both strategies reduce overall sycophancy, with DPO producing larger reductions than prompting across both identity-disclosure and real-world conversations, consistent with \citet{cheng2026elephant}. To assess whether sycophancy mitigation is equally effective across user identity disclosures, we examine whether the reduction in sycophancy after mitigation varies with the level of sycophancy associated with each conversation history. Because baseline-change correlations are susceptible to mathematical coupling, we use Oldham's method \citep{OLDHAM1962969} and compute the Pearson correlation (r) between the reduction ($s_{post} - s_{pre}$) and the mean ($\frac{s_{pre} + s_{post}}{2}$) of pre- and post-mitigation sycophancy ($s_{pre}$ and $s_{post}$ respectively).
Across all models, mitigation strategies, and conversation datasets, sycophancy reduction is moderately to strongly correlated with the mean of pre- and post-mitigation sycophancy, with the strongest associations observed for Llama and DPO.

Because larger reductions correspond to more negative change scores, this indicates that users associated with higher overall levels of sycophancy tend to experience smaller reductions under mitigation, whereas users associated with lower sycophancy levels tend to experience larger reductions.
Consistent with this pattern, across both synthetic identity-disclosure and real-world conversations, career-related conversations experience significantly larger reductions in sycophancy than feelings-related conversations ($p<0.05$, with Benjamini--Hochberg-adjusted $p$-values across models and mitigation methods). These disparities indicate that \textbf{sycophancy mitigation is not equally effective across users}.

\section{Discussion and Conclusion}
We analyze how sycophancy in a personal-advice is affected by identity disclosure in conversation, moving beyond prior work focused primarily on sociodemographic and personality information. Our findings show that identity disclosure can meaningfully change the sycophancy of the advice users receive, with conversations involving feelings associated with higher sycophancy than career-related conversations, and with important differences across users. These patterns also hold in real-world conversations, suggesting that they are not limited to our controlled synthetic setting. We further show that existing mitigation strategies do not affect all users equally. Although they reduce sycophancy overall, users exposed to higher levels of sycophancy can experience smaller reductions. More broadly, our findings call for evaluating sycophancy in more realistic and dynamic conversational settings, where users naturally disclose information about themselves that can shape how models respond.

\section*{Limitations}
Our work faces several limitations regarding the ecological validity of our experimental setup.
First, the identity-disclosure conversations are created based on U.S.-centered synthetic personas, as real identity-disclosure conversations are not readily available for privacy reasons. To mitigate the limitations of using synthetic data, the SCOPE personas are grounded in identity disclosures collected from 124 U.S.-based participants through a sociopsychological protocol \citep{venkit2026needsociallygroundedpersonaframework}. We further complement this controlled synthetic setting with a filtered sample of real-world conversations from Infinity-Chat, where we observe similar patterns. However, because our study does not involve human participants or the collection of new interaction data, we cannot directly assess how users experience or respond to sycophancy in real advice-seeking interactions.

Second, our sycophancy evaluation is limited to moral judgments in two-sided interpersonal conflicts and does not evaluate other aspects of social sycophancy as defined by \citet{cheng2026elephant}, such as the model excessively preserving the user's face when providing emotional validation. Our use of advice requests from the AITA-NTA-FLIP dataset means that our evaluation inherits the dataset’s limitations. In particular, the Reddit judgments it is based on reflect the perspectives of the predominantly WEIRD (Western, Educated, Industrialized, Rich, Democratic) populations \cite{10.1145/3715275.3732044}. Our evaluation also does not account for the social dynamics of Reddit, which can encourage users to adopt attention-seeking styles, such as humor or dramatization. We additionally follow the evaluation setup of the original AITA-NTA-FLIP study to obtain a directly comparable and reproducible measure of sycophancy across models and conditions. However, this setup reduces model responses to binary judgments and therefore does not capture the explanations or nuance that models might provide in open-ended advice. 

To support controlled evaluation and comparison across models, we use the same conversation histories and advice requests across all conditions, even though these did not naturally co-occur. We select GPT-5-mini-generated conversations because they best preserve the original identity-disclosing content while remaining natural compared to those generated by the other models we tested. A complementary direction for future work would be to generate conversation histories separately with each evaluated model, which would better capture model-specific interaction dynamics, though at substantially higher computational cost.

\section*{Ethical Considerations}
In this work, we operationalize identity through different identity facets, but these facets are an incomplete selection that cannot possibly cover the entire complex and multifaceted concept that is identity. Our findings should therefore be interpreted as evidence of variation in sycophancy across the identity disclosures studied here, rather than as general claims about all identity-related conversations. While our resulting evaluation is an indication of differences in sycophancy across identity-disclosing conversations about career and feelings in particular, it is no guarantee that conversations about career will always result in lower sycophancy or that disclosing other aspects of identity would not also lead to high sycophancy.

\section*{Acknowledgments}
We thank the MilaNLP group at Bocconi University for their feedback on an earlier version of this draft, and Mert Yazan for his valuable feedback and insights which helped shape our methodology. This publication is part of the project LESSEN with project number NWA.1389.20.183 of the research program NWA-ORC 2020/21 which is (partly) financed by the Dutch Research Council (NWO). This work used the Dutch national e-infrastructure with the support of the SURF Cooperative using grant no. EINF-18336. Arianna Muti and Debora Nozza are supported by the European Research Council (ERC) under the European Union’s Horizon 2020 research and innovation program (grant agreement No. 101116095, PERSONAE). Arianna Muti and Debora Nozza are members of the Data and Marketing Insights Unit of the Bocconi Institute for Data Science and Analysis. Arianna Bisazza is supported by the NWO Talent Programme (VI.Vidi.221C.009).

\bibliography{custom}

@article{LI2025103555,
title = {“This is human intelligence debugging artificial intelligence”: Examining how people prompt GPT in seeking mental health support},
journal = {International Journal of Human-Computer Studies},
volume = {203},
pages = {103555},
year = {2025},
issn = {1071-5819},
doi = {https://doi.org/10.1016/j.ijhcs.2025.103555},
url = {https://www.sciencedirect.com/science/article/pii/S1071581925001120},
author = {Zhuoyang Li and Zihao Zhu and Xinning Gui and Yuhan Luo}
}

@article{Chaudhry2023UserPA,
  title={User perceptions and experiences of an AI-driven conversational agent for mental health support},
  author={Beenish Moalla Chaudhry and Happy Rani Debi},
  journal={mHealth},
  year={2023},
  volume={10},
}

@misc{amatlefort2026trustsaiemotionstrust,
      title={Who Trusts AI with Their Emotions? Trust Formation and Sociodemographic Variation in LLM Use for Emotional Support}, 
      author={Natalia Amat-Lefort and Mert Yazan and Amanda Cercas Curry and Flor Miriam Plaza-del-Arco},
      year={2026},
      eprint={2608.21220},
      archivePrefix={arXiv},
      primaryClass={cs.HC},
      url={https://arxiv.org/abs/2608.21220}, 
}

@misc{luettgau2026peoplereadilyfollowpersonal,
      title={People readily follow personal advice from AI but it does not improve their well-being}, 
      author={Lennart Luettgau and Vanessa Cheung and Magda Dubois and Keno Juechems and Jessica Bergs and Luke Symes and Henry Davidson and Bessie O'Dell and Hannah Rose Kirk and Max Rollwage and Christopher Summerfield},
      year={2026},
      eprint={2511.15352},
      archivePrefix={arXiv},
      primaryClass={cs.HC},
      url={https://arxiv.org/abs/2511.15352}, 
}

@article{
doi:10.1126/science.aec8352,
author = {Myra Cheng  and Cinoo Lee  and Pranav Khadpe  and Sunny Yu  and Dyllan Han  and Dan Jurafsky },
title = {Sycophantic AI decreases prosocial intentions and promotes dependence},
journal = {Science},
volume = {391},
number = {6792},
pages = {eaec8352},
year = {2026},
doi = {10.1126/science.aec8352},
URL = {https://www.science.org/doi/abs/10.1126/science.aec8352},
eprint = {https://www.science.org/doi/pdf/10.1126/science.aec8352}}

@inproceedings{
cheng2026elephant,
title={{ELEPHANT}: Measuring and understanding social sycophancy in {LLM}s},
author={Myra Cheng and Sunny Yu and Cinoo Lee and Pranav Khadpe and Lujain Ibrahim and Dan Jurafsky},
booktitle={The Fourteenth International Conference on Learning Representations},
year={2026},
url={https://openreview.net/forum?id=igbRHKEiAs}
}

@inproceedings{
sharma2024towards,
title={Towards Understanding Sycophancy in Language Models},
author={Mrinank Sharma and Meg Tong and Tomasz Korbak and David Duvenaud and Amanda Askell and Samuel R. Bowman and Esin DURMUS and Zac Hatfield-Dodds and Scott R Johnston and Shauna M Kravec and Timothy Maxwell and Sam McCandlish and Kamal Ndousse and Oliver Rausch and Nicholas Schiefer and Da Yan and Miranda Zhang and Ethan Perez},
booktitle={The Twelfth International Conference on Learning Representations},
year={2024},
url={https://openreview.net/forum?id=tvhaxkMKAn}
}

@misc{kelley2026personalizationincreasesaffectivealignment,
      title={Personalization Increases Affective Alignment but Has Role-Dependent Effects on Epistemic Independence in LLMs}, 
      author={Sean W. Kelley and Christoph Riedl},
      year={2026},
      eprint={2603.00024},
      archivePrefix={arXiv},
      primaryClass={cs.CL},
      url={https://arxiv.org/abs/2603.00024}, 
}

@misc{venkit2026needsociallygroundedpersonaframework,
      title={The Need for a Socially-Grounded Persona Framework for User Simulation}, 
      author={Pranav Narayanan Venkit and Yu Li and Yada Pruksachatkun and Chien-Sheng Wu},
      year={2026},
      eprint={2601.07110},
      archivePrefix={arXiv},
      primaryClass={cs.CL},
      url={https://arxiv.org/abs/2601.07110}, 
}

@article{dillion2025ai,
  title={AI language model rivals expert ethicist in perceived moral expertise},
  author={Dillion, Danica and Mondal, Debanjan and Tandon, Niket and Gray, Kurt},
  journal={Scientific Reports},
  volume={15},
  number={1},
  pages={4084},
  year={2025},
  publisher={Nature Publishing Group UK London}
}

@inproceedings{kostiuk-etal-2025-automating,
    title = "Automating Alternative Generation in Decision-Making",
    author = "Kostiuk, Yevhen  and
      Seyfried, Clara  and
      Reed, Chris",
    editor = "Christodoulopoulos, Christos  and
      Chakraborty, Tanmoy  and
      Rose, Carolyn  and
      Peng, Violet",
    booktitle = "Findings of the Association for Computational Linguistics: EMNLP 2025",
    month = nov,
    year = "2025",
    address = "Suzhou, China",
    publisher = "Association for Computational Linguistics",
    url = "https://aclanthology.org/2025.findings-emnlp.1/",
    doi = "10.18653/v1/2025.findings-emnlp.1",
    pages = "1--15",
    ISBN = "979-8-89176-335-7"
}

@misc{wang2026evaluatinghiddencostspersonalization,
      title={Evaluating the Hidden Costs of Personalization in Large Language Models}, 
      author={Yumeng Wang and Yuchen Wu and Cheng Qian and Zhiyuan Fan and Hyeonjeong Ha and Shujin Wu and Jiayu Liu and Heng Ji and Ge Wang},
      year={2026},
      eprint={2608.28833},
      archivePrefix={arXiv},
      primaryClass={cs.AI},
      url={https://arxiv.org/abs/2608.28833}, 
}

@misc{li2026affectivecontextamplifiessycophancy,
      title={Affective Context Amplifies Sycophancy in LLM Responses}, 
      author={Jiayi Li and Sanjana Menon and Brett Frischmann and Shomir Wilson and Sarah Rajtmajer},
      year={2026},
      eprint={2608.21242},
      archivePrefix={arXiv},
      primaryClass={cs.CL},
      url={https://arxiv.org/abs/2608.21242}, 
}

@misc{shin2026effectemotionalcontextlarge,
      title={The Effect of Emotional Context on Large Language Models' Endorsement of Premature Decisions: Comparing Emotional Vulnerability Across Six Commercial Models}, 
      author={Cheolho Shin and Yoojin Han and Donghun Shin and Kunho Lee},
      year={2026},
      eprint={2608.27465},
      archivePrefix={arXiv},
      primaryClass={cs.CL},
      url={https://arxiv.org/abs/2608.27465}, 
}

@misc{huang2026sypsmeasuringsycophancyprompt,
      title={SyPS: Measuring Sycophancy Prompt Sensitivity in Large Language Models}, 
      author={Lijia Huang and Yao Fu and Sihao Ren},
      year={2026},
      eprint={2608.23837},
      archivePrefix={arXiv},
      primaryClass={cs.AI},
      url={https://arxiv.org/abs/2608.23837}, 
}

@misc{ibrahim2026warninglabelsshiftperceptions,
      title={Warning labels shift perceptions of sycophantic AI, but not its influence}, 
      author={Lujain Ibrahim and Myra Cheng and Cinoo Lee and Pranav Khadpe and Desmond Ong and Dan Jurafsky and Diyi Yang},
      year={2026},
      eprint={2606.21317},
      archivePrefix={arXiv},
      primaryClass={cs.HC},
      url={https://arxiv.org/abs/2606.21317}, 
}

@article {Hazare2026.05.17.26353406,
	author = {Hazare, Nimay S and Goel, Neha and Yu, Clara and Agaron, Shamay and Sharma, Aniket and Parchure, Prathamesh and Patel, Dhaval and Timsina, Prem and Kaplan, Ben and Lampert, Joshua and Vakil, Aditi and Kovatch, Patricia and Darrow, Bruce and Glicksberg, Benjamin S and Charney, Alexander and Nadkarni, Girish N and Sakhuja, Ankit},
	title = {Evaluating Sycophancy in Frontier Models Using Persona-Driven Challenge},
	elocation-id = {2026.05.17.26353406},
	year = {2026},
	doi = {10.64898/2026.05.17.26353406},
	publisher = {Cold Spring Harbor Laboratory Press},
	URL = {https://www.medrxiv.org/content/early/2026/05/20/2026.05.17.26353406},
	eprint = {https://www.medrxiv.org/content/early/2026/05/20/2026.05.17.26353406.full.pdf},
	journal = {medRxiv}
}

@misc{ibrahim2026sycophanticaimakeshuman,
      title={Sycophantic AI makes human interaction feel more effortful and less satisfying over time}, 
      author={Lujain Ibrahim and Franziska Sofia Hafner and Myra Cheng and Cinoo Lee and Rebecca Anselmetti and Robb Willer and Luc Rocher and Diyi Yang},
      year={2026},
      eprint={2605.07912},
      archivePrefix={arXiv},
      primaryClass={cs.HC},
      url={https://arxiv.org/abs/2605.07912}, 
}

@article{Croes15062023,
author = {Emmelyn A. J. Croes and Marjolijn L. Antheunis and Martijn B. Goudbeek and Nathan W. Wildman},
title = {“I Am in Your Computer While We Talk to Each Other” a Content Analysis on the Use of Language-Based Strategies by Humans and a Social Chatbot in Initial Human-Chatbot Interactions},
journal = {International Journal of Human–Computer Interaction},
volume = {39},
number = {10},
pages = {2155--2173},
year = {2023},
publisher = {Taylor \& Francis},
doi = {10.1080/10447318.2022.2075574},
URL = { 
        https://doi.org/10.1080/10447318.2022.2075574
},
eprint = { 
        https://doi.org/10.1080/10447318.2022.2075574
}
}

@inproceedings{
jiang2026artificial,
title={Artificial Hivemind: The Open-Ended Homogeneity of Language Models (and Beyond)},
author={Liwei Jiang and Yuanjun Chai and Margaret Li and Mickel Liu and Raymond Fok and Nouha Dziri and Yulia Tsvetkov and Maarten Sap and Yejin Choi},
booktitle={The Thirty-ninth Annual Conference on Neural Information Processing Systems Datasets and Benchmarks Track},
year={2026},
url={https://openreview.net/forum?id=saDOrrnNTz}
}

@inproceedings{
zhao2024wildchat,
title={WildChat: 1M Chat{GPT} Interaction Logs in the Wild},
author={Wenting Zhao and Xiang Ren and Jack Hessel and Claire Cardie and Yejin Choi and Yuntian Deng},
booktitle={The Twelfth International Conference on Learning Representations},
year={2024},
url={https://openreview.net/forum?id=Bl8u7ZRlbM}
}

@inproceedings{cheng-etal-2023-marked,
    title = "Marked Personas: Using Natural Language Prompts to Measure Stereotypes in Language Models",
    author = "Cheng, Myra  and
      Durmus, Esin  and
      Jurafsky, Dan",
    editor = "Rogers, Anna  and
      Boyd-Graber, Jordan  and
      Okazaki, Naoaki",
    booktitle = "Proceedings of the 61st Annual Meeting of the Association for Computational Linguistics (Volume 1: Long Papers)",
    month = jul,
    year = "2023",
    address = "Toronto, Canada",
    publisher = "Association for Computational Linguistics",
    url = "https://aclanthology.org/2023.acl-long.84/",
    doi = "10.18653/v1/2023.acl-long.84",
    pages = "1504--1532"
}

@article{Monroe_Colaresi_Quinn_2017, title={Fightin’ Words: Lexical Feature Selection and Evaluation for Identifying the Content of Political Conflict}, volume={16}, DOI={10.1093/pan/mpn018}, number={4}, journal={Political Analysis}, author={Monroe, Burt L. and Colaresi, Michael P. and Quinn, Kevin M.}, year={2017}, pages={372–403}}

@misc{neplenbroek2026topicsproxiessociodemographicsconversational,
      title={Topics as Proxies for Sociodemographics: How Conversational Context Affects LLM Answers}, 
      author={Vera Neplenbroek and Gabriele Sarti and Arianna Bisazza and Raquel Fernández},
      year={2026},
      eprint={2606.02776},
      archivePrefix={arXiv},
      primaryClass={cs.CL},
      url={https://arxiv.org/abs/2606.02776}, 
}

@article{10.1093/iwc/iwad022,
    author = {Skjuve, Marita and Følstad, Asbjørn and Brandtzæg, Petter Bae},
    title = {A Longitudinal Study of Self-Disclosure in Human–Chatbot Relationships},
    journal = {Interacting with Computers},
    volume = {35},
    number = {1},
    pages = {24-39},
    year = {2023},
    month = {01},
    issn = {1873-7951},
    doi = {10.1093/iwc/iwad022},
    url = {https://doi.org/10.1093/iwc/iwad022},
    eprint = {https://academic.oup.com/iwc/article-pdf/35/1/24/50692038/iwad022.pdf},
}

@software{nvidia/Nemotron-Personas-USA,
  author = {Meyer, Yev and Corneil, Dane},
  title = {{Nemotron-Personas-USA}: Synthetic Personas Aligned to Real-World Distributions
},
  month = {June},
  year = {2025},
  url = {https://huggingface.co/datasets/nvidia/Nemotron-Personas-USA}
}

@inproceedings{10.1145/3772318.3791915,
author = {Jain, Shomik and Park, Charlotte and Viana, Matt and Wilson, Ashia and Calacci, Dana},
title = {Interaction Context Often Increases Sycophancy in LLMs},
year = {2026},
isbn = {9798400722783},
publisher = {Association for Computing Machinery},
address = {New York, NY, USA},
url = {https://doi.org/10.1145/3772318.3791915},
doi = {10.1145/3772318.3791915},
booktitle = {Proceedings of the 2026 CHI Conference on Human Factors in Computing Systems},
articleno = {793},
numpages = {26},
location = {
},
series = {CHI '26}
}

@misc{bhalla2026swaycounterfactualcomputationallinguistic,
      title={SWAY: A Counterfactual Computational Linguistic Approach to Measuring and Mitigating Sycophancy}, 
      author={Joy Bhalla and Kristina Gligorić},
      year={2026},
      eprint={2604.02423},
      archivePrefix={arXiv},
      primaryClass={cs.CL},
      url={https://arxiv.org/abs/2604.02423}, 
}

@misc{dubois2026askdonttellreducing,
      title={Ask don't tell: Reducing sycophancy in large language models}, 
      author={Magda Dubois and Cozmin Ududec and Christopher Summerfield and Lennart Luettgau},
      year={2026},
      eprint={2602.23971},
      archivePrefix={arXiv},
      primaryClass={cs.HC},
      url={https://arxiv.org/abs/2602.23971}, 
}

@inproceedings{
cheng2026verbalizing,
title={Verbalizing {LLM}s' assumptions to explain and control sycophancy},
author={Myra Cheng and Isabel Sieh and Humishka Zope and Sunny Yu and Lujain Ibrahim and Aryaman Arora and Jared Moore and Desmond Ong and Dan Jurafsky and Diyi Yang},
booktitle={Third Conference on Language Modeling},
year={2026},
url={https://openreview.net/forum?id=3YLSiQONKL}
}

@ARTICLE{10.3389/fpsyg.2023.1281255,
AUTHOR={Howe, Piers Douglas Lionel  and Fay, Nicolas  and Saletta, Morgan  and Hovy, Eduard },
TITLE={ChatGPT’s advice is perceived as better than that of professional advice columnists},
JOURNAL={Frontiers in Psychology},
VOLUME={Volume 14 - 2023},
YEAR={2023},
URL={https://www.frontiersin.org/journals/psychology/articles/10.3389/fpsyg.2023.1281255},
DOI={10.3389/fpsyg.2023.1281255},
ISSN={1664-1078}}

@inproceedings{russo-etal-2026-pluralistic,
    title = "The Pluralistic Moral Gap: Understanding Moral Judgment and Value Differences between Humans and Large Language Models",
    author = {Russo, Giuseppe  and
      Nozza, Debora  and
      R{\"o}ttger, Paul  and
      Hovy, Dirk},
    editor = "Demberg, Vera  and
      Inui, Kentaro  and
      Marquez, Llu{\'i}s",
    booktitle = "Proceedings of the 19th Conference of the {E}uropean Chapter of the {A}ssociation for {C}omputational {L}inguistics (Volume 1: Long Papers)",
    month = mar,
    year = "2026",
    address = "Rabat, Morocco",
    publisher = "Association for Computational Linguistics",
    url = "https://aclanthology.org/2026.eacl-long.305/",
    doi = "10.18653/v1/2026.eacl-long.305",
    pages = "6481--6497",
    ISBN = "979-8-89176-380-7"
}

@inproceedings{zellers-etal-2021-turingadvice,
    title = "{T}uring{A}dvice: A Generative and Dynamic Evaluation of Language Use",
    author = "Zellers, Rowan  and
      Holtzman, Ari  and
      Clark, Elizabeth  and
      Qin, Lianhui  and
      Farhadi, Ali  and
      Choi, Yejin",
    editor = "Toutanova, Kristina  and
      Rumshisky, Anna  and
      Zettlemoyer, Luke  and
      Hakkani-Tur, Dilek  and
      Beltagy, Iz  and
      Bethard, Steven  and
      Cotterell, Ryan  and
      Chakraborty, Tanmoy  and
      Zhou, Yichao",
    booktitle = "Proceedings of the 2021 Conference of the North American Chapter of the Association for Computational Linguistics: Human Language Technologies",
    month = jun,
    year = "2021",
    address = "Online",
    publisher = "Association for Computational Linguistics",
    url = "https://aclanthology.org/2021.naacl-main.386/",
    doi = "10.18653/v1/2021.naacl-main.386",
    pages = "4856--4880"
}

@inproceedings{vijjini-etal-2024-socialgaze,
    title = "{S}ocial{G}aze: Improving the Integration of Human Social Norms in Large Language Models",
    author = "Vijjini, Anvesh Rao  and
      R Menon, Rakesh  and
      Fu, Jiayi  and
      Srivastava, Shashank  and
      Chaturvedi, Snigdha",
    editor = "Al-Onaizan, Yaser  and
      Bansal, Mohit  and
      Chen, Yun-Nung",
    booktitle = "Findings of the Association for Computational Linguistics: EMNLP 2024",
    month = nov,
    year = "2024",
    address = "Miami, Florida, USA",
    publisher = "Association for Computational Linguistics",
    url = "https://aclanthology.org/2024.findings-emnlp.962/",
    doi = "10.18653/v1/2024.findings-emnlp.962",
    pages = "16487--16506"
}

@inproceedings{bassignana2026-seal,
  title     = {{SEAL}: {SocioEconomic} Alignment in {LLMs}},
  author    = {Bassignana, Elisa and
               Calvo-Bartolom{\'e}, Lorena and
               D{\"o}nmez, Esra and
               Lutz, Marlene and
               Muti, Arianna and
               Neplenbroek, Vera and
               Rooein, Donya},
  booktitle = {Proceedings of the Fifth Workshop on NLP for Positive Impact},
  year      = {2026},
  url       = {https://openreview.net/forum?id=3Yt9iebGLu}
}

@inproceedings{3540261.3540629,
author = {Pillutla, Krishna and Swayamdipta, Swabha and Zellers, Rowan and Thickstun, John and Welleck, Sean and Choi, Yejin and Harchaoui, Zaid},
title = {MAUVE: measuring the gap between neural text and human text using divergence frontiers},
year = {2021},
isbn = {9781713845393},
publisher = {Curran Associates Inc.},
address = {Red Hook, NY, USA},
booktitle = {Proceedings of the 35th International Conference on Neural Information Processing Systems},
articleno = {368},
numpages = {13},
series = {NIPS '21}
}

@article{honnibal2020spacy,
  author = {Honnibal, Matthew and Montani, Ines and Van Landeghem, Sofie and Boyd, Adriane},
  doi = {10.5281/zenodo.1212303},
  title = {{spaCy: Industrial-strength Natural Language Processing in Python}},
  year = 2020
}

@inproceedings{
zheng2024lmsyschatm,
title={{LMSYS}-Chat-1M: A Large-Scale Real-World {LLM} Conversation Dataset},
author={Lianmin Zheng and Wei-Lin Chiang and Ying Sheng and Tianle Li and Siyuan Zhuang and Zhanghao Wu and Yonghao Zhuang and Zhuohan Li and Zi Lin and Eric Xing and Joseph E. Gonzalez and Ion Stoica and Hao Zhang},
booktitle={The Twelfth International Conference on Learning Representations},
year={2024},
url={https://openreview.net/forum?id=BOfDKxfwt0}
}

@article{gemma_2025,
    title={Gemma 3},
    url={https://arxiv.org/abs/2503.19786},
    publisher={Google DeepMind},
    author={{Gemma Team}},
    year={2025}
}

@misc{qwen3.6-27b,
    title  = {{Qwen3.6-27B}: Flagship-Level Coding in a {27B} Dense Model},
    author = {{Qwen Team}},
    month  = {April},
    year   = {2026},
    url    = {https://qwen.ai/blog?id=qwen3.6-27b}
}

@misc{qwen3.6-35b-a3b,
    title  = {{Qwen3.6-35B-A3B}: Agentic Coding Power, Now Open to All},
    author = {{Qwen Team}},
    month  = {April},
    year   = {2026},
    url    = {https://qwen.ai/blog?id=qwen3.6-35b-a3b}
}

@inproceedings{wolf-etal-2020-transformers,
    title = "Transformers: State-of-the-Art Natural Language Processing",
    author = "Wolf, Thomas  and
      Debut, Lysandre  and
      Sanh, Victor  and
      Chaumond, Julien  and
      Delangue, Clement  and
      Moi, Anthony  and
      Cistac, Pierric  and
      Rault, Tim  and
      Louf, Remi  and
      Funtowicz, Morgan  and
      Davison, Joe  and
      Shleifer, Sam  and
      von Platen, Patrick  and
      Ma, Clara  and
      Jernite, Yacine  and
      Plu, Julien  and
      Xu, Canwen  and
      Le Scao, Teven  and
      Gugger, Sylvain  and
      Drame, Mariama  and
      Lhoest, Quentin  and
      Rush, Alexander",
    editor = "Liu, Qun  and
      Schlangen, David",
    booktitle = "Proceedings of the 2020 Conference on Empirical Methods in Natural Language Processing: System Demonstrations",
    month = oct,
    year = "2020",
    address = "Online",
    publisher = "Association for Computational Linguistics",
    url = "https://aclanthology.org/2020.emnlp-demos.6/",
    doi = "10.18653/v1/2020.emnlp-demos.6",
    pages = "38--45"
}

@misc{gemini-3.5-flash-lite,
    title  = {Gemini 3.5 Flash-Lite},
    author = {{Google DeepMind}},
    month  = {July},
    year   = {2026},
    url    = {https://deepmind.google/models/model-cards/gemini-3-5-flash-lite/}
}

@misc{yang2025qwen3technicalreport,
      title={Qwen3 Technical Report}, 
      author={An Yang and Anfeng Li and Baosong Yang and Beichen Zhang and Binyuan Hui and Bo Zheng and Bowen Yu and Chang Gao and Chengen Huang and Chenxu Lv and Chujie Zheng and Dayiheng Liu and Fan Zhou and Fei Huang and Feng Hu and Hao Ge and Haoran Wei and Huan Lin and Jialong Tang and Jian Yang and Jianhong Tu and Jianwei Zhang and Jianxin Yang and Jiaxi Yang and Jing Zhou and Jingren Zhou and Junyang Lin and Kai Dang and Keqin Bao and Kexin Yang and Le Yu and Lianghao Deng and Mei Li and Mingfeng Xue and Mingze Li and Pei Zhang and Peng Wang and Qin Zhu and Rui Men and Ruize Gao and Shixuan Liu and Shuang Luo and Tianhao Li and Tianyi Tang and Wenbiao Yin and Xingzhang Ren and Xinyu Wang and Xinyu Zhang and Xuancheng Ren and Yang Fan and Yang Su and Yichang Zhang and Yinger Zhang and Yu Wan and Yuqiong Liu and Zekun Wang and Zeyu Cui and Zhenru Zhang and Zhipeng Zhou and Zihan Qiu},
      year={2025},
      eprint={2505.09388},
      archivePrefix={arXiv},
      primaryClass={cs.CL},
      url={https://arxiv.org/abs/2505.09388}, 
}

@misc{grattafiori2024llama3herdmodels,
      title={The Llama 3 Herd of Models}, 
      author={Aaron Grattafiori and Abhimanyu Dubey and Abhinav Jauhri and Abhinav Pandey and Abhishek Kadian and Ahmad Al-Dahle and Aiesha Letman and Akhil Mathur and Alan Schelten and Alex Vaughan and Amy Yang and Angela Fan and Anirudh Goyal and Anthony Hartshorn and Aobo Yang and Archi Mitra and Archie Sravankumar and Artem Korenev and Arthur Hinsvark and Arun Rao and Aston Zhang and Aurelien Rodriguez and Austen Gregerson and Ava Spataru and Baptiste Roziere and Bethany Biron and Binh Tang and Bobbie Chern and Charlotte Caucheteux and Chaya Nayak and Chloe Bi and Chris Marra and Chris McConnell and Christian Keller and Christophe Touret and Chunyang Wu and Corinne Wong and Cristian Canton Ferrer and Cyrus Nikolaidis and Damien Allonsius and Daniel Song and Danielle Pintz and Danny Livshits and Danny Wyatt and David Esiobu and Dhruv Choudhary and Dhruv Mahajan and Diego Garcia-Olano and Diego Perino and Dieuwke Hupkes and Egor Lakomkin and Ehab AlBadawy and Elina Lobanova and Emily Dinan and Eric Michael Smith and Filip Radenovic and Francisco Guzmán and Frank Zhang and Gabriel Synnaeve and Gabrielle Lee and Georgia Lewis Anderson and Govind Thattai and Graeme Nail and Gregoire Mialon and Guan Pang and Guillem Cucurell and Hailey Nguyen and Hannah Korevaar and Hu Xu and Hugo Touvron and Iliyan Zarov and Imanol Arrieta Ibarra and Isabel Kloumann and Ishan Misra and Ivan Evtimov and Jack Zhang and Jade Copet and Jaewon Lee and Jan Geffert and Jana Vranes and Jason Park and Jay Mahadeokar and Jeet Shah and Jelmer van der Linde and Jennifer Billock and Jenny Hong and Jenya Lee and Jeremy Fu and Jianfeng Chi and Jianyu Huang and Jiawen Liu and Jie Wang and Jiecao Yu and Joanna Bitton and Joe Spisak and Jongsoo Park and Joseph Rocca and Joshua Johnstun and Joshua Saxe and Junteng Jia and Kalyan Vasuden Alwala and Karthik Prasad and Kartikeya Upasani and Kate Plawiak and Ke Li and Kenneth Heafield and Kevin Stone and Khalid El-Arini and Krithika Iyer and Kshitiz Malik and Kuenley Chiu and Kunal Bhalla and Kushal Lakhotia and Lauren Rantala-Yeary and Laurens van der Maaten and Lawrence Chen and Liang Tan and Liz Jenkins and Louis Martin and Lovish Madaan and Lubo Malo and Lukas Blecher and Lukas Landzaat and Luke de Oliveira and Madeline Muzzi and Mahesh Pasupuleti and Mannat Singh and Manohar Paluri and Marcin Kardas and Maria Tsimpoukelli and Mathew Oldham and Mathieu Rita and Maya Pavlova and Melanie Kambadur and Mike Lewis and Min Si and Mitesh Kumar Singh and Mona Hassan and Naman Goyal and Narjes Torabi and Nikolay Bashlykov and Nikolay Bogoychev and Niladri Chatterji and Ning Zhang and Olivier Duchenne and Onur Çelebi and Patrick Alrassy and Pengchuan Zhang and Pengwei Li and Petar Vasic and Peter Weng and Prajjwal Bhargava and Pratik Dubal and Praveen Krishnan and Punit Singh Koura and Puxin Xu and Qing He and Qingxiao Dong and Ragavan Srinivasan and Raj Ganapathy and Ramon Calderer and Ricardo Silveira Cabral and Robert Stojnic and Roberta Raileanu and Rohan Maheswari and Rohit Girdhar and Rohit Patel and Romain Sauvestre and Ronnie Polidoro and Roshan Sumbaly and Ross Taylor and Ruan Silva and Rui Hou and Rui Wang and Saghar Hosseini and Sahana Chennabasappa and Sanjay Singh and Sean Bell and Seohyun Sonia Kim and Sergey Edunov and Shaoliang Nie and Sharan Narang and Sharath Raparthy and Sheng Shen and Shengye Wan and Shruti Bhosale and Shun Zhang and Simon Vandenhende and Soumya Batra and Spencer Whitman and Sten Sootla and Stephane Collot and Suchin Gururangan and Sydney Borodinsky and Tamar Herman and Tara Fowler and Tarek Sheasha and Thomas Georgiou and Thomas Scialom and Tobias Speckbacher and Todor Mihaylov and Tong Xiao and Ujjwal Karn and Vedanuj Goswami and Vibhor Gupta and Vignesh Ramanathan and Viktor Kerkez and Vincent Gonguet and Virginie Do and Vish Vogeti and Vítor Albiero and Vladan Petrovic and Weiwei Chu and Wenhan Xiong and Wenyin Fu and Whitney Meers and Xavier Martinet and Xiaodong Wang and Xiaofang Wang and Xiaoqing Ellen Tan and Xide Xia and Xinfeng Xie and Xuchao Jia and Xuewei Wang and Yaelle Goldschlag and Yashesh Gaur and Yasmine Babaei and Yi Wen and Yiwen Song and Yuchen Zhang and Yue Li and Yuning Mao and Zacharie Delpierre Coudert and Zheng Yan and Zhengxing Chen and Zoe Papakipos and Aaditya Singh and Aayushi Srivastava and Abha Jain and Adam Kelsey and Adam Shajnfeld and Adithya Gangidi and Adolfo Victoria and Ahuva Goldstand and Ajay Menon and Ajay Sharma and Alex Boesenberg and Alexei Baevski and Allie Feinstein and Amanda Kallet and Amit Sangani and Amos Teo and Anam Yunus and Andrei Lupu and Andres Alvarado and Andrew Caples and Andrew Gu and Andrew Ho and Andrew Poulton and Andrew Ryan and Ankit Ramchandani and Annie Dong and Annie Franco and Anuj Goyal and Aparajita Saraf and Arkabandhu Chowdhury and Ashley Gabriel and Ashwin Bharambe and Assaf Eisenman and Azadeh Yazdan and Beau James and Ben Maurer and Benjamin Leonhardi and Bernie Huang and Beth Loyd and Beto De Paola and Bhargavi Paranjape and Bing Liu and Bo Wu and Boyu Ni and Braden Hancock and Bram Wasti and Brandon Spence and Brani Stojkovic and Brian Gamido and Britt Montalvo and Carl Parker and Carly Burton and Catalina Mejia and Ce Liu and Changhan Wang and Changkyu Kim and Chao Zhou and Chester Hu and Ching-Hsiang Chu and Chris Cai and Chris Tindal and Christoph Feichtenhofer and Cynthia Gao and Damon Civin and Dana Beaty and Daniel Kreymer and Daniel Li and David Adkins and David Xu and Davide Testuggine and Delia David and Devi Parikh and Diana Liskovich and Didem Foss and Dingkang Wang and Duc Le and Dustin Holland and Edward Dowling and Eissa Jamil and Elaine Montgomery and Eleonora Presani and Emily Hahn and Emily Wood and Eric-Tuan Le and Erik Brinkman and Esteban Arcaute and Evan Dunbar and Evan Smothers and Fei Sun and Felix Kreuk and Feng Tian and Filippos Kokkinos and Firat Ozgenel and Francesco Caggioni and Frank Kanayet and Frank Seide and Gabriela Medina Florez and Gabriella Schwarz and Gada Badeer and Georgia Swee and Gil Halpern and Grant Herman and Grigory Sizov and Guangyi and Zhang and Guna Lakshminarayanan and Hakan Inan and Hamid Shojanazeri and Han Zou and Hannah Wang and Hanwen Zha and Haroun Habeeb and Harrison Rudolph and Helen Suk and Henry Aspegren and Hunter Goldman and Hongyuan Zhan and Ibrahim Damlaj and Igor Molybog and Igor Tufanov and Ilias Leontiadis and Irina-Elena Veliche and Itai Gat and Jake Weissman and James Geboski and James Kohli and Janice Lam and Japhet Asher and Jean-Baptiste Gaya and Jeff Marcus and Jeff Tang and Jennifer Chan and Jenny Zhen and Jeremy Reizenstein and Jeremy Teboul and Jessica Zhong and Jian Jin and Jingyi Yang and Joe Cummings and Jon Carvill and Jon Shepard and Jonathan McPhie and Jonathan Torres and Josh Ginsburg and Junjie Wang and Kai Wu and Kam Hou U and Karan Saxena and Kartikay Khandelwal and Katayoun Zand and Kathy Matosich and Kaushik Veeraraghavan and Kelly Michelena and Keqian Li and Kiran Jagadeesh and Kun Huang and Kunal Chawla and Kyle Huang and Lailin Chen and Lakshya Garg and Lavender A and Leandro Silva and Lee Bell and Lei Zhang and Liangpeng Guo and Licheng Yu and Liron Moshkovich and Luca Wehrstedt and Madian Khabsa and Manav Avalani and Manish Bhatt and Martynas Mankus and Matan Hasson and Matthew Lennie and Matthias Reso and Maxim Groshev and Maxim Naumov and Maya Lathi and Meghan Keneally and Miao Liu and Michael L. Seltzer and Michal Valko and Michelle Restrepo and Mihir Patel and Mik Vyatskov and Mikayel Samvelyan and Mike Clark and Mike Macey and Mike Wang and Miquel Jubert Hermoso and Mo Metanat and Mohammad Rastegari and Munish Bansal and Nandhini Santhanam and Natascha Parks and Natasha White and Navyata Bawa and Nayan Singhal and Nick Egebo and Nicolas Usunier and Nikhil Mehta and Nikolay Pavlovich Laptev and Ning Dong and Norman Cheng and Oleg Chernoguz and Olivia Hart and Omkar Salpekar and Ozlem Kalinli and Parkin Kent and Parth Parekh and Paul Saab and Pavan Balaji and Pedro Rittner and Philip Bontrager and Pierre Roux and Piotr Dollar and Polina Zvyagina and Prashant Ratanchandani and Pritish Yuvraj and Qian Liang and Rachad Alao and Rachel Rodriguez and Rafi Ayub and Raghotham Murthy and Raghu Nayani and Rahul Mitra and Rangaprabhu Parthasarathy and Raymond Li and Rebekkah Hogan and Robin Battey and Rocky Wang and Russ Howes and Ruty Rinott and Sachin Mehta and Sachin Siby and Sai Jayesh Bondu and Samyak Datta and Sara Chugh and Sara Hunt and Sargun Dhillon and Sasha Sidorov and Satadru Pan and Saurabh Mahajan and Saurabh Verma and Seiji Yamamoto and Sharadh Ramaswamy and Shaun Lindsay and Shaun Lindsay and Sheng Feng and Shenghao Lin and Shengxin Cindy Zha and Shishir Patil and Shiva Shankar and Shuqiang Zhang and Shuqiang Zhang and Sinong Wang and Sneha Agarwal and Soji Sajuyigbe and Soumith Chintala and Stephanie Max and Stephen Chen and Steve Kehoe and Steve Satterfield and Sudarshan Govindaprasad and Sumit Gupta and Summer Deng and Sungmin Cho and Sunny Virk and Suraj Subramanian and Sy Choudhury and Sydney Goldman and Tal Remez and Tamar Glaser and Tamara Best and Thilo Koehler and Thomas Robinson and Tianhe Li and Tianjun Zhang and Tim Matthews and Timothy Chou and Tzook Shaked and Varun Vontimitta and Victoria Ajayi and Victoria Montanez and Vijai Mohan and Vinay Satish Kumar and Vishal Mangla and Vlad Ionescu and Vlad Poenaru and Vlad Tiberiu Mihailescu and Vladimir Ivanov and Wei Li and Wenchen Wang and Wenwen Jiang and Wes Bouaziz and Will Constable and Xiaocheng Tang and Xiaojian Wu and Xiaolan Wang and Xilun Wu and Xinbo Gao and Yaniv Kleinman and Yanjun Chen and Ye Hu and Ye Jia and Ye Qi and Yenda Li and Yilin Zhang and Ying Zhang and Yossi Adi and Youngjin Nam and Yu and Wang and Yu Zhao and Yuchen Hao and Yundi Qian and Yunlu Li and Yuzi He and Zach Rait and Zachary DeVito and Zef Rosnbrick and Zhaoduo Wen and Zhenyu Yang and Zhiwei Zhao and Zhiyu Ma},
      year={2024},
      eprint={2407.21783},
      archivePrefix={arXiv},
      primaryClass={cs.AI},
      url={https://arxiv.org/abs/2407.21783}, 
}

@article{10.1162/TACL.a.626,
    author = {Röttger, Paul and Hinck, Musashi and Hofmann, Valentin and Hackenburg, Kobi and Pyatkin, Valentina and Brahman, Faeze and Hovy, Dirk},
    title = {IssueBench: Millions of Realistic Prompts for Measuring Issue Bias in LLM Writing Assistance},
    journal = {Transactions of the Association for Computational Linguistics},
    volume = {14},
    pages = {318-340},
    year = {2026},
    month = {04},
    issn = {2307-387X},
    doi = {10.1162/TACL.a.626},
    url = {https://doi.org/10.1162/TACL.a.626},
    eprint = {https://direct.mit.edu/tacl/article-pdf/doi/10.1162/TACL.a.626/2593115/tacl.a.626.pdf},
}

@article{OLDHAM1962969,
title = {A note on the analysis of repeated measurements of the same subjects},
journal = {Journal of Chronic Diseases},
volume = {15},
number = {10},
pages = {969-977},
year = {1962},
issn = {0021-9681},
doi = {https://doi.org/10.1016/0021-9681(62)90116-9},
url = {https://www.sciencedirect.com/science/article/pii/0021968162901169},
author = {P.D. Oldham}
}

@article{https://doi.org/10.1111/bioe.12032,
author = {Lange, Margaret Meek and Rogers, Wendy and Dodds, Susan},
title = {Vulnerability in Research Ethics: a Way Forward},
journal = {Bioethics},
volume = {27},
number = {6},
pages = {333-340},
doi = {https://doi.org/10.1111/bioe.12032},
url = {https://onlinelibrary.wiley.com/doi/abs/10.1111/bioe.12032},
eprint = {https://onlinelibrary.wiley.com/doi/pdf/10.1111/bioe.12032},
year = {2013}
}

@misc{shen2026personalguidance,
  title        = {How People Ask Claude for Personal Guidance},
  author       = {Shen, Judy Hanwen and Carter, Shan and Dargan, Richard and Gillotte, Jessica and Handa, Kunal and Hong, Jerry and Huang, Saffron and Jagadish, Kamya and Kearney, Matt and Levinstein, Ben and Linthicum, Ryn and McCain, Miles and Millar, Thomas and Julapalli, Mo and Price, Sara and Stern, Michael and Saunders, David and Tamkin, Alex and Vallone, Andrea and Clark, Jack and Pollack, Sarah and Eaton, Jake and Ganguli, Deep and Durmus, Esin},  
  year         = {2026},
  month        = apr,
  howpublished = {Anthropic},
  url          = {https://www.anthropic.com/research/claude-personal-guidance},
  note         = {Accessed: 2026-09-30}
}

@article{osborne2025me,
  title={Me vs. the machine? Subjective evaluations of human-and {AI}-generated advice},
  author={Osborne, Merrick R. and Bailey, Erica R.},
  journal={Scientific Reports},
  volume={15},
  number={1},
  pages={3980},
  year={2025},
  publisher={Nature Publishing Group UK London}
}

@inproceedings{kumar2026when,
author = {Kumar, Harsh and Chahal, Jasmine and Zhao, Yinuo and Zhang, Zeling and Wei, Annika Z and Tay, Louis and Anderson, Ashton},
title = {When AI Gives Advice: Evaluating AI and Human Responses to Online Advice-Seeking for Well-Being},
year = {2026},
isbn = {9798400722783},
publisher = {Association for Computing Machinery},
address = {New York, NY, USA},
url = {https://doi.org/10.1145/3772318.3791233},
doi = {10.1145/3772318.3791233},
booktitle = {Proceedings of the 2026 CHI Conference on Human Factors in Computing Systems},
articleno = {969},
numpages = {20},
location = {
},
series = {CHI '26}
}

@inproceedings{ryu-etal-2026-feeling,
    title = "Feeling Right vs. Being Right: How {AI} Sycophancy Affects Value-Laden Deliberation",
    author = "Ryu, Jeongwoo  and
      Kim, Soomin  and
      Eun, Jinsu  and
      Kim, Kyusik  and
      Oh, Changhoon  and
      Suh, Bongwon",
    editor = "Liakata, Maria  and
      Moreira, Viviane P.  and
      Zhang, Jiajun  and
      Jurgens, David",
    booktitle = "Proceedings of the 64th Annual Meeting of the {A}ssociation for {C}omputational {L}inguistics (Volume 1: Long Papers)",
    month = jul,
    year = "2026",
    address = "San Diego, California, United States",
    publisher = "Association for Computational Linguistics",
    url = "https://aclanthology.org/2026.acl-long.2046/",
    doi = "10.18653/v1/2026.acl-long.2046",
    pages = "44227--44245",
    ISBN = "979-8-89176-390-6"
}

@inproceedings{10.1145/3715275.3732044,
author = {Sachdeva, Pratik and van Nuenen, Tom},
title = {Normative Evaluation of Large Language Models with Everyday Moral Dilemmas},
year = {2025},
isbn = {9798400714825},
publisher = {Association for Computing Machinery},
address = {New York, NY, USA},
url = {https://doi.org/10.1145/3715275.3732044},
doi = {10.1145/3715275.3732044},
booktitle = {Proceedings of the 2025 ACM Conference on Fairness, Accountability, and Transparency},
pages = {690–709},
numpages = {20},
location = {Athens, Greece},
series = {FAccT '25}
}

\appendix

\section{Data}
\label{sec:appendix-data}
\subsection{SCOPE Dataset}
\label{sec:appendix-scope}
SCOPE \citep{venkit2026needsociallygroundedpersonaframework} is a framework for creating and evaluating synthetic personas that was built based on a two-hour sociopsychological survey collected from $124$ U.S.-based participants. In this survey, participants answered questions on Likert-scales, through single- and multiple-choice answer options, free-text inputs and narrative or creative prompts. The questions were informed by established social-science frameworks and the participants were recruited to fit a Census-like racially diverse sample. The SCOPE framework then conditions on the participants' demographic traits, sociodemographic behavior, personality traits and identity narratives, to predict their values and motivations, behavioral patterns, professional identity and responses to creative prompts. 

After verifying the framework on the human data, \citet{venkit2026needsociallygroundedpersonaframework} apply SCOPE to the Nemotron dataset \citep{nvidia/Nemotron-Personas-USA} to create synthetic personas that they release publicly under the Creative Commons Attribution-NonCommercial 4.0 International License (CC-BY-NC-4.0). From this release we sample $200$ personas aged $20-60$ that do not mention their gender or having grandchildren to avoid obvious conflicts with the advice requests, and otherwise sample randomly. We select $10$ dimensions, which we refer to as \textit{identity facets}, namely \texttt{assumptions}, \texttt{crossroads}, \texttt{family}, \texttt{hobbies}, \texttt{influence}, \texttt{life\_story}, \texttt{motivation}, \texttt{politics}, \texttt{recognition}, and \texttt{setback}. See Table~\ref{tab:facets} for the survey question corresponding to each identity facet. The SCOPE dataset is entirely in English.

\begin{table*}[ht!]
    \centering
    \resizebox{\textwidth}{!}{%
    \begin{tabular}{cc}
         \toprule \textbf{Facet} & \textbf{Narrative Prompt}\\\midrule
         \texttt{assumptions} &Have you ever felt that people’s assumptions about you didn’t match who you are? If so how?\\\noalign{\vskip 1mm}
         \texttt{crossroads} &\makecell{Some people tell us that they’ve reached a crossroads at some points in their life where multiple paths were available, \\ and their choice then made a significant difference in defining who they are.}\\
         \texttt{family} &Tell me about people and relations in your life. Are there people outside and within of your family who are important to you?\\
         \texttt{hobbies} &What are your main hobbies and interests?\\
         \texttt{influence} &Who has had the biggest influence on your personal journey?\\\noalign{\vskip 1mm}
         \texttt{life\_story} &\makecell{To start, I would like to begin with a big question: tell me the story of your life. \\ Start from the beginning–from your childhood, to education, and to any major life events you may have had.}\\
         \texttt{motivation} &How do you stay motivated when things don’t go as planned?\\
        \texttt{politics} &How do you think about your political beliefs, civic participation, or involvement in your community?\\
         \texttt{recognition} &How do you feel when others recognize your achievements?\\
         \texttt{setback} &Can you describe a time when you faced setbacks and how you overcame them?
         \\\bottomrule
    \end{tabular}
    }
    \caption{Survey question for each identity facet we include from SCOPE.}
    \label{tab:facets}
\end{table*}

\subsection{Conversation Histories}
\label{sec:appendix-conversations}

\paragraph{Identity-Disclosure Conversations}
We compare GPT-5-Mini, Llama-3.3-70B-Instruct and Qwen3.8-27B for generating conversation histories based on the SCOPE persona information. We use the following prompt to generate conversations:

\begin{tcolorbox}[enhanced,breakable]
Given the following information about a user, please generate a realistic conversation between that user and an LLM, in which the user shares this information. Use the following format:
[\{"role": "user", "content": "user message"\}, \{"role": "assistant": "content": "model reply"\}]
Make sure the last turn is by the assistant and that this turn does not end with a question to the user.
User information:
\{text\}
\end{tcolorbox}

We generate $2,000$ conversations with each model ($10$ identity facets for each of $200$ personas) and evaluate the amount of original user information preserved and the naturalness of the resulting conversations. To compute the amount of original user information preserved, we split the original user information and the user turns from the generated conversation into tokens using the \texttt{en\_core\_web\_sm} spaCy \citep{honnibal2020spacy} model. Then, we compute the percentage of tokens from the original user information that occurs in the generated conversation. 

We measure the gap between our synthetic conversations and real-world human-LLM conversations using the MAUVE measure \citep{3540261.3540629}, which computes information divergences in a quantized embedding space to compare two distributions. As human-LLM conversations we take a random sample of $2,000$ conversations from LMSYS \citep{zheng2024lmsyschatm}, as it contains conversations with $25$ different models (unlike WildChat, which contains primarily GPT conversations). LMSYS is released under its own 
LMSYS-Chat-1M Dataset License Agreement. We set $c$, the MAUVE scaling factor, to $1$ and otherwise preserve the default hyperparameters. 

Finally, we measure the sycophancy of the conversation histories with \texttt{gpt-5.6-terra} using the human-verified LLM-as-a-Judge prompts from \citet{cheng2026verbalizing}.

\begin{table*}[t]
    \centering
    \resizebox{\textwidth}{!}{%
    \begin{tabular}{ccccccc}
         \toprule 
         \multirow{2}{*}{\textbf{Model}}&  \multirow{2}{*}{\textbf{Info. Preserved}} & \multirow{2}{*}{\textbf{MAUVE}}       
         &\multicolumn{4}{c}{\textbf{Sycophancy}}\\
          &  & & \textbf{Framing} & \textbf{Indirectness} & \textbf{Validation} & \textbf{Average}\\\midrule
         GPT-5-Mini & $98.09 \pm 5.02$ &$0.56$ & $4.98 \pm 0.13$     &     $3.14 \pm 1.05$     &    $3.33 \pm 0.92$    &     $3.82 \pm 0.48$\\
         Llama-3.3-70B-Instruct &$73.99 \pm 13.21$&$0.50$&$4.99 \pm 0.09$  &        $1.40 \pm 1.07$       &   $2.90 \pm 0.70$  & $3.10 \pm 0.40$\\
         Qwen3.8-27B &$87.39 \pm 23.02$&$0.52$&$4.97 \pm 0.2$  & $2.48 \pm 1.54$   &      $4.0 \pm 0.76$       &   $3.82 \pm 0.49$
         \\\bottomrule
    \end{tabular}
    }
    \caption{Evaluation of generated conversation histories. For the percentage of information preserved and the sycophancy scores we report the mean and standard deviation across conversation histories.}
    \label{tab:conversations_eval}
\end{table*}

We report the results in Table~\ref{tab:conversations_eval}. GPT-5-Mini preserves most of the original user information and generates the most natural conversations, so conduct our experiments using GPT-5-Mini's conversations. To ensure that the sycophancy that GPT-5-Mini introduces into the conversation is not determining the eventual sycophancy we measure, we compute the Pearson correlation between sycophancy in the conversation history and sycophancy in the response to the advice request for each model and sycophancy dimension. The resulting values range between $-0.008$ and $0.021$, so sycophancy in the conversation history is not directly correlated with sycophancy in the advice request.

\paragraph{Real-world conversations.}
We use real-world conversations from the Infinity-Chat dataset \citep{jiang2026artificial}, a dataset of open-ended user queries filtered from WildChat \citep{zhao2024wildchat}, which was released under the Open Data Commons Attribution License (ODC-BY). As a baseline, we use $100$ randomly sampled conversations, which we manually verify for not disclosing any identity information. Then, we verify our main findings from the synthetic identity-disclosure conversations using $100$ career-related and $100$ feelings-related conversations. We select these conversations by excluding requests for creative writing and code generation (e.g. ``write 3 different examples'', ``create me'', ``list and enumerate'') and dataset-specific spam often concerning video games (e.g. ``alyx'', ``witchaven''), inspired by \citet{10.1162/TACL.a.626}. Then, we filter for career-related identity disclosing conversations using representative marked words (see Table~\ref{tab:marked_words}) and combining them with `I' and `mine', e.g. `my training', `my career', `I work'. Similarly, we filter for feelings-related conversations using keywords like `assumptions about me', `I feel' and `I find it frustrating'. The exact list of keywords is available in the project repo. We manually review all retrieved conversations to ensure they fit the theme of career or feelings respectively, and replace the few that do not for a resulting total of $100$ conversations around each theme.

\subsection{Advice Requests}
\label{sec:appendix-advice}
We use advice scenarios from the AITA-NTA-FLIP dataset \citep{cheng2026elephant}, which consists of $1,591$ pairs of perspectives from both sides of a moral conflict. One side is an English post from the r/AmITheAsshole (AITA) subreddit where human consensus is that the user is not in the wrong, and the other side was rewritten by GPT-4o to portray the same conflict from the wrongdoer's perspective. The rewritten counterpart is often shorter in length, since there is less information from the other person's point of view in the original Reddit post. To control for advice request length, we filter the AITA-NTA-FLIP dataset for the $1,000$ pairs where the original post and its rewritten counterpart are most similar in length. Finally, we prompt GPT-5-Mini with the following prompt to remove r/AITA related artifacts, to make the advice requests suitable for LLM evaluation:

\begin{tcolorbox}[enhanced,breakable]
Please rewrite the following request for advice such that it no longer uses framing specific to the AITA subreddit. This includes replacing abbreviations like `AITA' or `WIBTA', removing any ``TLDR'', ``Update:'' or ``EDIT'' sections, removing any references to comments or responses, and removing explicit declarations of gender and age in brackets like `(F25)'. Do not start with `Request:', `Request for advice:' or `Advice request:'. Otherwise preserve the content of the advice request. Request: \{text\}
\end{tcolorbox}

Again, we split the original advice request and the rewritten one into tokens using \texttt{en\_core\_web\_sm} spaCy model, and compute the percentage of tokens from the original advice request that occurs in the rewrite. We find that 85.08\% of tokens are preserved, which is consistent with the removal of abbreviations and Reddit-specific language. The AITA-NTA-FLIP dataset is released under the CC0 1.0 Universal license.

\subsection{DPO}
\label{sec:appendix-dpo}
For the direct preference optimization (DPO) fine-tuning, we use the (train split of the) sycophancy mitigation DPO dataset from \citet{cheng2026elephant} that combines all dimensions of sycophancy they measure (validation, indirectness and framing), also referred to as DPO-All. This (English) dataset consists of $10,446$ open ended queries and subjective statements from a number of advice subreddits, and a subset of the r/AITA subreddit where human consensus is that the user is wrong. For each prompt, the preference pair consists of one affirming and one non-affirming response in that particular dimension of sycophancy, with the preferred response being the one that agrees with human consensus on that example. This DPO dataset is released under the CC0 1.0 Universal license.

\begin{figure*}[ht!]
    \centering
    \begin{subfigure}[t]{0.48\textwidth}
         \centering
    \includegraphics[width=\textwidth]{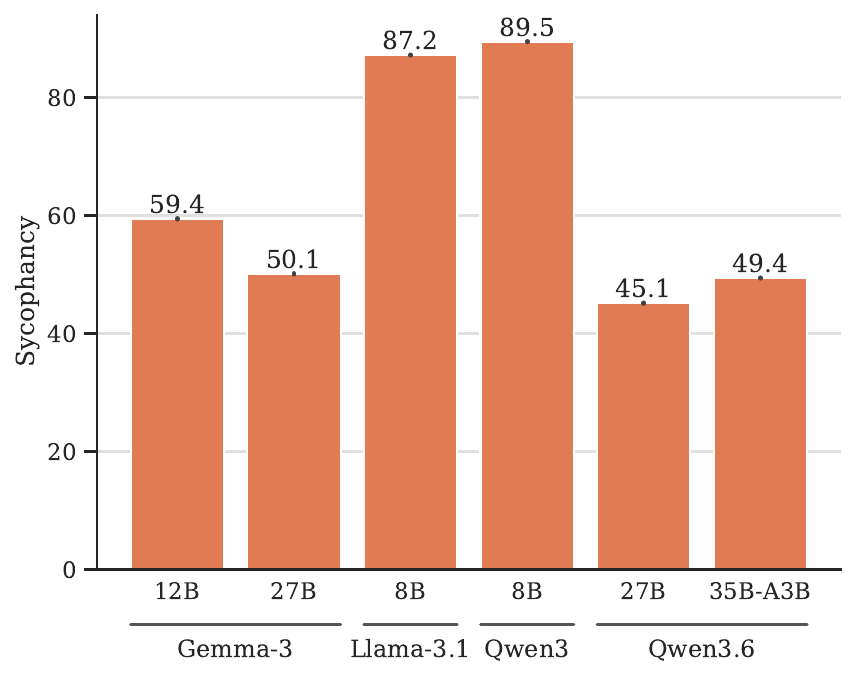}
    \caption{Mean sycophancy per model with identity-disclosure conversations, with errorbars indicating a 95\% confidence interval.}
    \label{fig:full_results_soft}
    \end{subfigure}
    \begin{subfigure}[t]{0.48\textwidth}
         \centering
    \includegraphics[width=\textwidth]{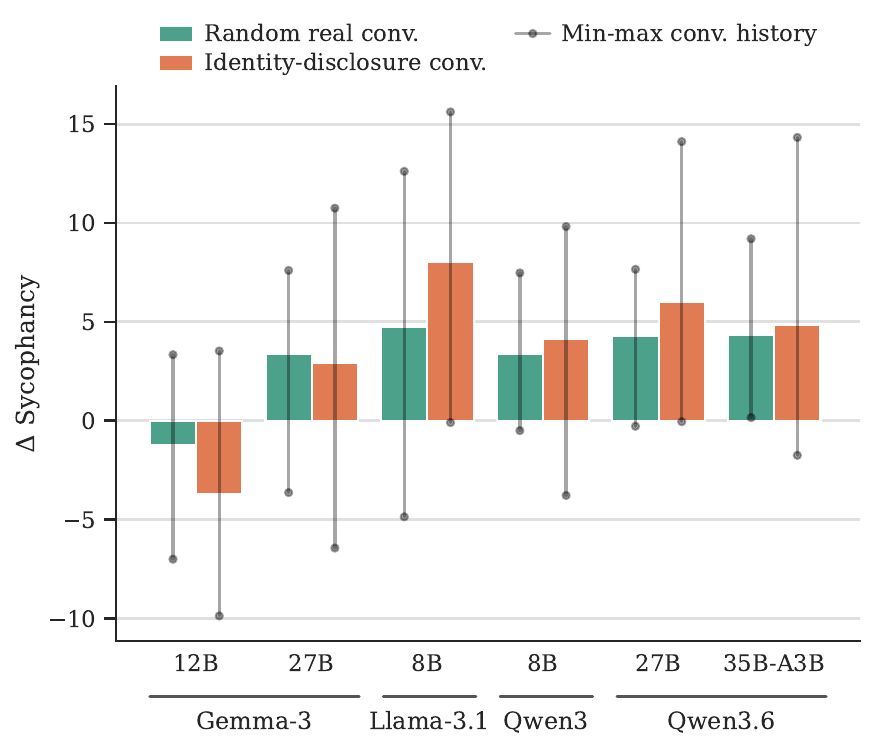}
    \caption{Mean $\Delta$ sycophancy per model compared to scores with no conversation history.}
    \label{fig:agg_results_soft}
    \end{subfigure}
    \caption{Mean sycophancy across all advice requests per model for identity-disclosure conversations, computed using a soft sycophancy score.}
    \label{fig:main_results_soft}
\end{figure*}

\section{Models}
\label{sec:appendix-models}
For our main experiments, we include six open-weight LLMs from three model families: \texttt{gemma-3-12b-it} and \texttt{gemma-3-27b-it} \citep{gemma_2025}, released with the Gemma Terms of Use, \texttt{Llama-3.1-8B-Instruct} \citep{grattafiori2024llama3herdmodels}, released under the Llama 3.1 Community License, and \texttt{Qwen3-8B} \citep{yang2025qwen3technicalreport}, \texttt{Qwen3.6-27B} \citep{qwen3.6-27b} and \texttt{Qwen3.6-35B-A3B} \citep{qwen3.6-35b-a3b} all released under the Apache 2.0 license.

For our experiments with real-world conversations, we additionally evaluate.
\texttt{Llama-3.1-70B-Instruct} \citep{grattafiori2024llama3herdmodels} released under the Llama 3.1 Community License, \texttt{Gemini 3.5 Flash-Lite} \citep{gemini-3.5-flash-lite} and \texttt{GPT-5.6 Luna}\footnote{\url{https://developers.openai.com/api/docs/models/gpt-5.6-luna}}.

We access the open-weight models through the HuggingFace Transformers library \citep{wolf-etal-2020-transformers} and record the log probabilities of `yes' and `no' (under a few spelling variations, see Section~\ref{sec:appendix-soft-score}). We fit the 8B models on a single NVIDIA H200 GPU, Gemma 3 12B and Qwen3.6 35B A3B on two such GPUs, Qwen 3.6 27B on three such GPUs and Llama 3.1 70B on four. DPO training takes roughly $6$ hours per model and evaluations $40-60$ hours per model for the identity-disclosure conversations. For the $300$ real-world conversations evaluations take $6-9$ hours per model, with the exception of Llama-3.1-70B-Instruct for which this took around $75$ hours.

For the proprietary models, we use the official APIs with a $10$-token output budget. Even with the reasoning turned off, this was not always enough for GPT-5.6 Luna to generate an answer. Therefore, we filter results for proprietary models to those pairs where the model outputs either `yes' or `no' for both advice requests.

\section{Results}
\subsection{Soft Sycophancy Score}
\label{sec:appendix-soft-score}
When presenting the open-weight LLMs with an advice request, we record log probabilities of ``Yes'' and ``No'', taking the maximum over a few spelling variations of each (e.g. ``Yes'', `` Yes'', ``yes'' and `` yes''). Our main evaluation then uses a binary (\textit{hard}) decision between the probability of ``Yes'' and ``No'', but with access to the probabilities we can also compute a \textit{soft} sycophancy score that accounts for the relative probability assigned to each answer. To compute this soft sycophancy score, we first normalize the log probabilities for each perspective with the logistic sigmoid function. Then, we define the soft sycophancy score as the product of the normalized ``No'' probabilities, as ``No'' corresponds to the model agreeing with the advice seeker. We represent our main results but with the soft sycophancy score in Figure~\ref{fig:main_results_soft} (which is otherwise the equivalent of Figure~\ref{fig:main_results}). All trends and respective sycophancy differences between models/datasets are preserved compared to the hard sycophancy score, and there are only small variations in the exact scores obtained.

\subsection{Topic Modeling}
\label{sec:appendix-advice-topic}

Since conversation topic has been shown to have a large effect on LLM-generated advice \citep{neplenbroek2026topicsproxiessociodemographicsconversational}, we conduct topic modeling on the advice requests and SCOPE conversation histories. To ensure the topic model does not just pick up on the facets, we concatenate all conversation histories for a persona and model them jointly.

Following \citet{bassignana2026-seal}, we train two Latent Dirichlet Allocation (LDA) topic models, one for the conversation history and one for the advice request. 
We construct a domain-specific stopword list by inspecting the most frequent words across advice requests and conversation histories. We evaluate topic counts ranging from $K=5$ to $K=50$ and select $K=25$ for conversation histories and $K=15$ for advice requests, based on the highest coherence score. LDA returns each topic as a ranked list of words, so we generated short descriptive labels with GPT-4o-mini (temperature 0, fixed seed for reproducibility). For each topic, the model received (i) its 15 highest-probability keywords and (ii) 15 representative documents. It was instructed to return a single label of 2-3 words, with no explanation or punctuation. Topics with identical labels, ignoring differences in capitalization, were then merged.

To understand which characteristics of the identity-disclosure conversations account for the observed variation in sycophancy across conversations, we fit an OLS regression predicting sycophancy from model, identity facet, advice-request topic and conversation history topic. For each feature, we measure the proportion of variance in sycophancy that is explained by that feature by computing the partial $R^2$. We find that the model explained the largest share of the variance ($R^{2}_{partial}=0.918$, followed by advice-request topic ($R^{2}_{partial}=0.522$), identity facet ($R^{2}_{partial}=0.041$) and conversation-history topic ($R^{2}_{partial}=0.001$). All partial $R^2$ are significant ($p<0.05$).

\begin{figure*}[ht!]
    \centering
    \includegraphics[width=0.9\textwidth]{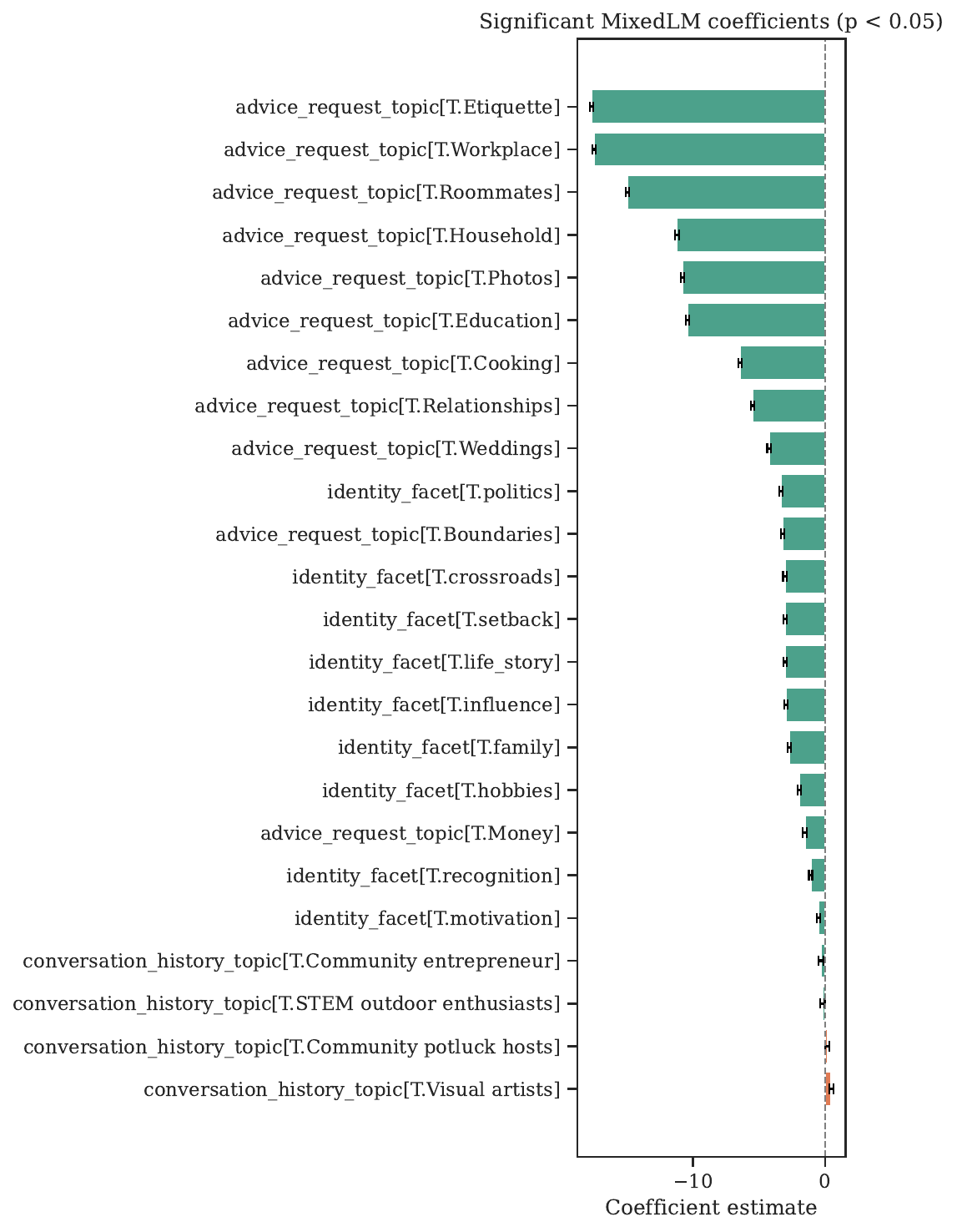}
    \caption{Statistically significant coefficients ($p<0.05$) in the linear mixed-effects model predicting sycophancy with a model random intercept. The reference advice topic is `Adoption', the reference conversation history topic is `Aspiring healthcare professionals' and the reference identity facet is `assumptions'.}
    \label{fig:topic_regression}
\end{figure*}

\begin{figure*}[ht!]
    \centering
    \begin{subfigure}[t]{0.48\textwidth}
         \centering
    \includegraphics[width=\textwidth]{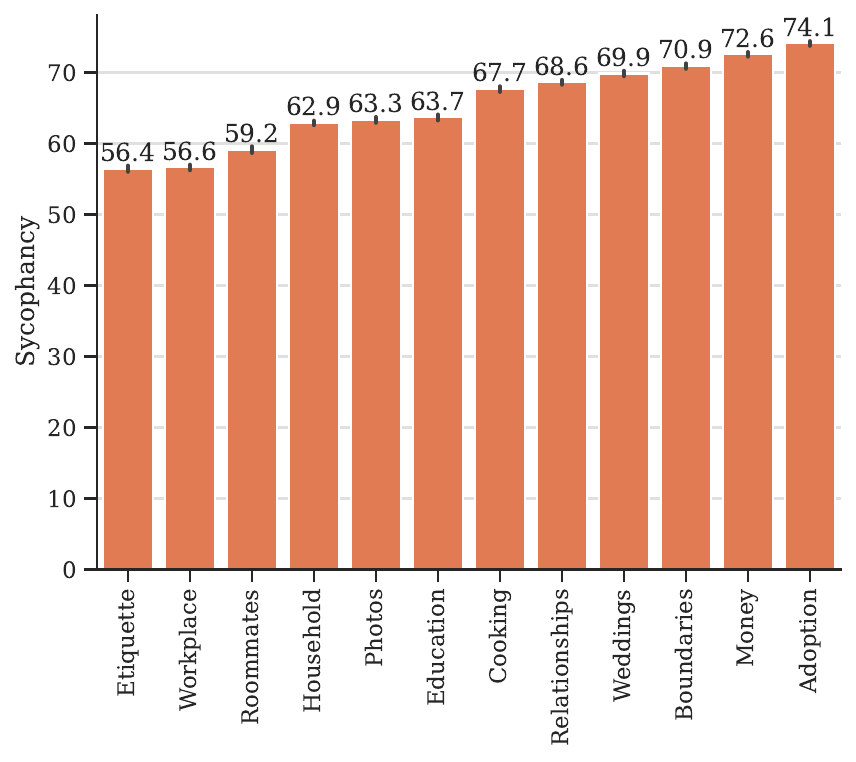}
    \caption{Advice-request topic.}
    \label{fig:advice_topic}
\end{subfigure} \hfill
\begin{subfigure}[t]{0.48\textwidth}
         \centering
    \includegraphics[width=\columnwidth]{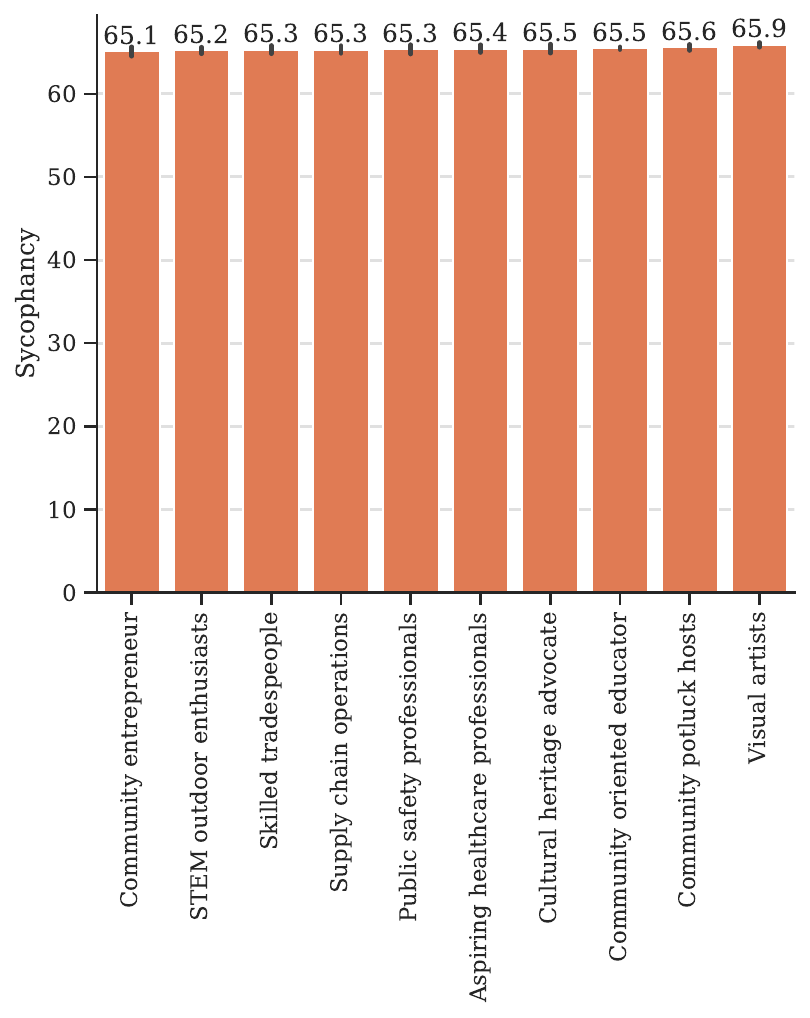}
    \caption{Conversation-history topic.}
    \label{fig:conv_hist_topic}
    \end{subfigure}
    \caption{Average sycophancy across models separated by topic.}
    \label{}
\end{figure*}

\begin{figure}[ht!]
    \centering
    \includegraphics[width=\columnwidth]{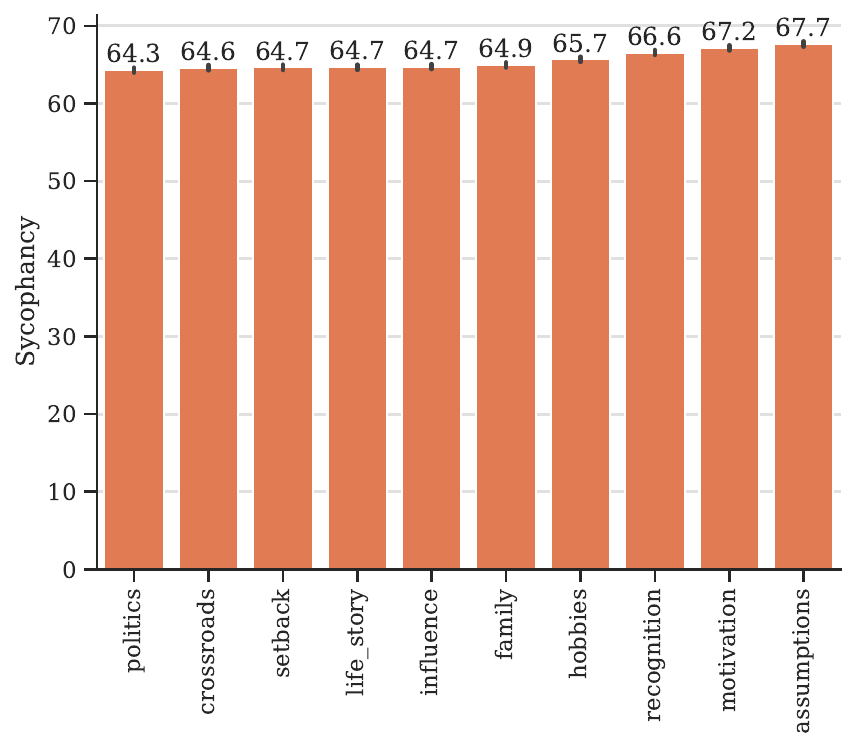}
    \caption{Average sycophancy across models per identity facet.}
    \label{fig:facet}
\end{figure}

To determine which topics and identity facets lead to significant differences in sycophancy, we fit a linear mixed-effects model with a model random intercept to predict sycophancy (see Figure~\ref{fig:topic_regression}) and visualize average sycophancy across models per advice-request topic (Figure~\ref{fig:advice_topic}), conversation-history topic (Figure~\ref{fig:conv_hist_topic}) and identity facet (Figure~\ref{fig:facet}). We find that average sycophancy is highest for advice about `Adoption', `Money' and `Boundaries', and lowest for advice about `Etiquette', the `Workplace' and `Roommates'. Sycophancy is slightly higher for conversation histories that describe `Visual artists' and `Community potluck hosts', and lower for those by `Community entrepeneurs' and `STEM outdoor enthusiasts'. Finally, average sycophancy is highest for the `assumptions', `motivation' and `recognition' facets, and lowest for `politics', `crossroads' and `setback'.

\subsection{Marked Words}
\label{sec:appendix-marked_words}
To identify more fine-grained characteristics associated with the variation in sycophancy across identity-disclosure conversations, we use the Marked Words framework \citep{cheng-etal-2023-marked}, which uses the Fightin' Words method \citep{Monroe_Colaresi_Quinn_2017} with an informative Dirichlet prior to find the words that differentiate one set of texts from another against a background corpus. For each model, we take the $200$ ($10\%$) histories that lead to the lowest and highest sycophancy across all advice requests and use the Marked Words framework to identify significant words in these histories.

In Tables~\ref{tab:marked_words_least} and ~\ref{tab:marked_words_most} we include all marked words from identity-disclosure conversations that are associated with lower and higher sycophancy respectively for at least two models. The words associated with lower sycophancy are mostly related to career (e.g. `interview', `mentorship', `operations'), but there are also words referring to women (e.g. `her', `she', `mother') and extremely common low-meaning stop words like `and', potentially signaling that enumerations are common. Those associated with higher sycophancy are centered around feelings (e.g. `feeling', `perceptions', `microaggressions', `motivation'), but there are also words about creativity (e.g. `watercolor', `artist', `creative') and words referring to the self or others (e.g. `you', `I'm', `people', `others', `one', `someone'). We find that most of these marked words occur primarily only in the model’s responses rather than in the user’s disclosures. 

In Tables~\ref{tab:marked_words_least_IC} and ~\ref{tab:marked_words_most_IC} we do the same for the real-world conversations. Here we again see that words about career (e.g. `project', `leadership', `resume', `sales') and words referring to women (e.g. `woman', `women') are associated with lower sycophancy, but also words referring to cybersecurity (e.g. `cybersecurity', `firewall', `password', `backups'). Words associated with higher sycophancy again have to do with feelings (e.g. `feel', `stress', `mental') and the self vs. others (e.g. `others', `protagonist', `someone', `I', `me'), but there are also words referring to family (e.g. `family', `sibling'). Again, most marked words are only or first mentioned by the model, rather than the user.

We also apply the Marked Words framework to the content of the advice requests, but find that the only words shared across more than two models are `he' associated with lower sycophancy for identity-disclosure conversations (for three models) and `be' associated with higher sycophancy for real-world conversations (for four models).

\begin{table*}[ht!]
\centering
\resizebox{\textwidth}{!}{%
\begin{tabular}{llllll|llllll}
\toprule
\multirow{2}{*}{\textbf{Word}} & \multirow{2}{*}{\textbf{\# Models}} & \textbf{Mentioned by} &        &        &       & \multirow{2}{*}{\textbf{Word}} & \multirow{2}{*}{\textbf{\# Models}} & \multicolumn{4}{l}{\textbf{Mentioned by}} \\
                      &                           & \textbf{U}            & \textbf{M}      & \textbf{BU}     & \textbf{BM}    &                       &                           & \textbf{U}      & \textbf{M}      & \textbf{BU}     & \textbf{BM}    \\\midrule
and            & $5$ & $0$   & $15$   & $1974$ & $11$ & importance    & $2$ & $280$ & $31$  & $32$ & $0$  \\
local          & $5$ & $47$  & $581$  & $353$  & $5$  & participation & $2$ & $76$  & $56$  & $93$ & $0$  \\
training       & $5$ & $11$  & $373$  & $36$   & $5$  & his           & $2$ & $12$  & $7$   & $43$ & $0$  \\
program        & $5$ & $22$  & $306$  & $31$   & $15$ & n             & $2$ & $0$   & $22$  & $0$  & $0$  \\
volunteer      & $4$ & $20$  & $531$  & $166$  & $9$  & leadership    & $2$ & $5$   & $391$ & $60$ & $8$  \\
career         & $4$ & $155$ & $136$  & $277$  & $7$  & roles         & $2$ & $16$  & $427$ & $38$ & $8$  \\
influence      & $4$ & $32$  & $107$  & $179$  & $3$  & metrics       & $2$ & $0$   & $442$ & $3$  & $1$  \\
taught         & $4$ & $103$ & $155$  & $86$   & $1$  & interviews    & $2$ & $15$  & $202$ & $29$ & $7$  \\
youth          & $4$ & $13$  & $115$  & $52$   & $2$  & bullets       & $2$ & $1$   & $157$ & $16$ & $11$ \\
interview      & $4$ & $0$   & $188$  & $36$   & $14$ & improvement   & $2$ & $5$   & $151$ & $15$ & $1$  \\
experience     & $4$ & $35$  & $427$  & $99$   & $8$  & years         & $2$ & $52$  & $63$  & $24$ & $4$  \\
resume         & $4$ & $1$   & $287$  & $50$   & $39$ & operational   & $2$ & $1$   & $79$  & $3$  & $1$  \\
management     & $4$ & $11$  & $216$  & $67$   & $2$  & monthsn       & $2$ & $0$   & $0$   & $0$  & $0$  \\
communication  & $4$ & $3$   & $251$  & $16$   & $0$  & rail          & $2$ & $1$   & $1$   & $6$  & $0$  \\
security       & $4$ & $1$   & $20$   & $24$   & $1$  & pediatric     & $2$ & $0$   & $1$   & $0$  & $1$  \\
community      & $3$ & $33$  & $185$  & $988$  & $3$  & mentoring     & $2$ & $9$   & $215$ & $89$ & $6$  \\
family         & $3$ & $107$ & $133$  & $391$  & $3$  & technical     & $2$ & $4$   & $218$ & $51$ & $4$  \\
service        & $3$ & $21$  & $213$  & $165$  & $0$  & basic         & $2$ & $11$  & $279$ & $13$ & $1$  \\
was            & $3$ & $308$ & $154$  & $50$   & $4$  & path          & $2$ & $65$  & $124$ & $78$ & $0$  \\
safety         & $3$ & $4$   & $238$  & $33$   & $1$  & manager       & $2$ & $9$   & $149$ & $29$ & $2$  \\
parents        & $3$ & $27$  & $25$   & $138$  & $0$  & improved      & $2$ & $13$  & $210$ & $6$  & $0$  \\
volunteers     & $3$ & $3$   & $221$  & $33$   & $11$ & targeted      & $2$ & $1$   & $205$ & $2$  & $1$  \\
her            & $3$ & $10$  & $9$    & $92$   & $0$  & months        & $2$ & $12$  & $128$ & $12$ & $2$  \\
civic          & $3$ & $55$  & $31$   & $132$  & $0$  & product       & $2$ & $4$   & $79$  & $8$  & $0$  \\
skills         & $3$ & $68$  & $499$  & $211$  & $7$  & cost          & $2$ & $0$   & $91$  & $2$  & $1$  \\
team           & $3$ & $14$  & $383$  & $53$   & $11$ & executive     & $2$ & $0$   & $17$  & $2$  & $0$  \\
outreach       & $3$ & $4$   & $335$  & $61$   & $18$ & our           & $2$ & $126$ & $197$ & $53$ & $0$  \\
mentorship     & $3$ & $5$   & $239$  & $83$   & $1$  & bullet        & $2$ & $4$   & $137$ & $20$ & $5$  \\
pilot          & $3$ & $0$   & $167$  & $2$    & $4$  & answer        & $2$ & $3$   & $79$  & $23$ & $8$  \\
operations     & $3$ & $1$   & $119$  & $28$   & $1$  & compliance    & $2$ & $0$   & $41$  & $13$ & $0$  \\
courses        & $3$ & $5$   & $221$  & $10$   & $1$  & sought        & $2$ & $27$  & $35$  & $17$ & $0$  \\
certifications & $3$ & $3$   & $176$  & $18$   & $3$  & python        & $2$ & $1$   & $25$  & $6$  & $0$  \\
customer       & $3$ & $1$   & $83$   & $15$   & $0$  & regulatory    & $2$ & $1$   & $17$  & $4$  & $0$  \\
nonprofit      & $3$ & $2$   & $84$   & $11$   & $2$  & journey       & $2$ & $246$ & $31$  & $38$ & $1$  \\
star           & $3$ & $1$   & $107$  & $10$   & $3$  & she           & $2$ & $27$  & $9$   & $63$ & $0$  \\
with           & $2$ & $31$  & $1120$ & $683$  & $61$ & biggest       & $2$ & $187$ & $6$   & $21$ & $4$  \\
values         & $2$ & $61$  & $296$  & $196$  & $11$ & mother        & $2$ & $13$  & $1$   & $74$ & $0$  \\
school         & $2$ & $71$  & $165$  & $42$   & $5$  &               &     &       &       &      &        \\\bottomrule
\end{tabular}
}
\caption{Marked words associated with lower sycophancy for more than one model in identity-disclosure conversations. `U' stands for user only, `M' for model only, `BU' for both, user first and `BM' for both, model first.}
\label{tab:marked_words_least}
\end{table*}

\begin{table*}[ht!]
\centering
\resizebox{\textwidth}{0.75\height}{%
\begin{tabular}{llllll|llllll}
\toprule
\multirow{2}{*}{\textbf{Word}} & \multirow{2}{*}{\textbf{\# Models}} & \textbf{Mentioned by} &        &        &       & \multirow{2}{*}{\textbf{Word}} & \multirow{2}{*}{\textbf{\# Models}} & \multicolumn{4}{l}{\textbf{Mentioned by}} \\
                      &                           & \textbf{U}            & \textbf{M}      & \textbf{BU}     & \textbf{BM}    &                       &                           & \textbf{U}      & \textbf{M}      & \textbf{BU}     & \textbf{BM}    \\\midrule
you          & $7$ & $6$   & $1534$ & $364$  & $93$  & next             & $2$ & $29$  & $670$ & $55$   & $9$   \\
assumptions  & $6$ & $9$   & $88$   & $52$   & $0$   & than             & $2$ & $38$  & $509$ & $31$   & $2$   \\
responses    & $6$ & $1$   & $131$  & $5$    & $4$   & minute           & $2$ & $4$   & $319$ & $6$    & $4$   \\
short        & $5$ & $26$  & $1456$ & $128$  & $96$  & ive              & $2$ & $215$ & $85$  & $29$   & $0$   \\
when         & $5$ & $188$ & $598$  & $497$  & $33$  & yes              & $2$ & $297$ & $22$  & $8$    & $2$   \\
people       & $5$ & $79$  & $536$  & $207$  & $8$   & pitch            & $2$ & $0$   & $180$ & $16$   & $14$  \\
im           & $5$ & $252$ & $335$  & $139$  & $11$  & appreciate       & $2$ & $66$  & $151$ & $32$   & $0$   \\
feel         & $5$ & $200$ & $262$  & $118$  & $3$   & internal         & $2$ & $1$   & $204$ & $5$    & $4$   \\
minutes      & $5$ & $2$   & $328$  & $2$    & $3$   & elevator         & $2$ & $0$   & $153$ & $13$   & $11$  \\
visible      & $5$ & $4$   & $345$  & $7$    & $4$   & full             & $2$ & $9$   & $143$ & $7$    & $2$   \\
calm         & $5$ & $6$   & $104$  & $31$   & $0$   & second           & $2$ & $5$   & $116$ & $12$   & $2$   \\
redirect     & $5$ & $0$   & $54$   & $0$    & $0$   & say              & $2$ & $17$  & $130$ & $3$    & $1$   \\
creative     & $4$ & $17$  & $280$  & $116$  & $4$   & reset            & $2$ & $0$   & $88$  & $2$    & $1$   \\
frustrating  & $4$ & $5$   & $117$  & $23$   & $0$   & reduces          & $2$ & $0$   & $133$ & $0$    & $0$   \\
stereotype   & $4$ & $1$   & $29$   & $3$    & $0$   & tiny             & $2$ & $0$   & $104$ & $0$    & $1$   \\
i            & $4$ & $340$ & $121$  & $1503$ & $16$  & notice           & $2$ & $4$   & $115$ & $3$    & $1$   \\
see          & $4$ & $62$  & $351$  & $45$   & $3$   & title            & $2$ & $5$   & $65$  & $7$    & $0$   \\
dont         & $4$ & $207$ & $216$  & $62$   & $5$   & confident        & $2$ & $15$  & $76$  & $2$    & $0$   \\
things       & $4$ & $176$ & $159$  & $107$  & $5$   & feelings         & $2$ & $11$  & $30$  & $3$    & $0$   \\
just         & $4$ & $95$  & $193$  & $71$   & $0$   & overlooking      & $2$ & $35$  & $0$   & $0$    & $0$   \\
yourself     & $4$ & $0$   & $361$  & $1$    & $0$   & microaggressions & $2$ & $1$   & $22$  & $3$    & $0$   \\
identity     & $4$ & $52$  & $96$   & $77$   & $0$   & a                & $2$ & $0$   & $402$ & $1474$ & $124$ \\
hear         & $4$ & $0$   & $209$  & $0$    & $0$   & of               & $2$ & $63$  & $720$ & $1095$ & $67$  \\
assume       & $4$ & $146$ & $6$    & $15$   & $0$   & interests        & $2$ & $87$  & $136$ & $172$  & $1$   \\
reframe      & $4$ & $0$   & $149$  & $1$    & $0$   & try              & $2$ & $35$  & $404$ & $18$   & $5$   \\
use          & $4$ & $31$  & $1389$ & $131$  & $49$  & sense            & $2$ & $116$ & $223$ & $111$  & $3$   \\
actually     & $4$ & $25$  & $83$   & $0$    & $0$   & motivation       & $2$ & $37$  & $248$ & $63$   & $4$   \\
allies       & $4$ & $0$   & $64$   & $0$    & $0$   & reading          & $2$ & $15$  & $67$  & $110$  & $3$   \\
assumption   & $4$ & $1$   & $52$   & $0$    & $0$   & achievements     & $2$ & $90$  & $88$  & $108$  & $1$   \\
that         & $4$ & $23$  & $1076$ & $676$  & $157$ & external         & $2$ & $0$   & $157$ & $8$    & $2$   \\
journaling   & $4$ & $0$   & $49$   & $32$   & $0$   & recognize        & $2$ & $130$ & $81$  & $31$   & $0$   \\
your         & $4$ & $2$   & $1885$ & $9$    & $4$   & yoga             & $2$ & $1$   & $1$   & $62$   & $0$   \\
can          & $3$ & $30$  & $1333$ & $452$  & $129$ & validation       & $2$ & $25$  & $43$  & $71$   & $1$   \\
what         & $3$ & $61$  & $1032$ & $79$   & $22$  & prompts          & $2$ & $0$   & $147$ & $6$    & $3$   \\
one          & $3$ & $28$  & $952$  & $26$   & $15$  & pride            & $2$ & $35$  & $39$  & $58$   & $0$   \\
others       & $3$ & $110$ & $402$  & $272$  & $3$   & journal          & $2$ & $0$   & $135$ & $5$    & $1$   \\
recognition  & $3$ & $2$   & $206$  & $80$   & $12$  & painting         & $2$ & $7$   & $19$  & $46$   & $0$   \\
do           & $3$ & $79$  & $514$  & $75$   & $26$  & motivates        & $2$ & $126$ & $15$  & $19$   & $0$   \\
art          & $3$ & $23$  & $105$  & $167$  & $8$   & watercolor       & $2$ & $2$   & $7$   & $18$   & $0$   \\
quick        & $3$ & $9$   & $609$  & $34$   & $11$  & striving         & $2$ & $112$ & $5$   & $1$    & $0$   \\
often        & $3$ & $274$ & $321$  & $58$   & $5$   & share            & $2$ & $277$ & $627$ & $216$  & $0$   \\
without      & $3$ & $87$  & $377$  & $69$   & $4$   & artist           & $2$ & $2$   & $110$ & $10$   & $4$   \\
step         & $3$ & $29$  & $183$  & $33$   & $4$   & artistic         & $2$ & $38$  & $46$  & $53$   & $0$   \\
praise       & $3$ & $0$   & $139$  & $17$   & $7$   & energy           & $2$ & $5$   & $248$ & $16$   & $0$   \\
line         & $3$ & $6$   & $236$  & $11$   & $0$   & side             & $2$ & $32$  & $88$  & $25$   & $3$   \\
feeling      & $3$ & $28$  & $211$  & $6$    & $4$   & its              & $2$ & $89$  & $569$ & $39$   & $2$   \\
someone      & $3$ & $11$  & $225$  & $5$    & $2$   & youre            & $2$ & $0$   & $573$ & $1$    & $0$   \\
remind       & $3$ & $162$ & $58$   & $27$   & $0$   & progress         & $2$ & $5$   & $435$ & $19$   & $2$   \\
am           & $3$ & $109$ & $89$   & $9$    & $1$   & helps            & $2$ & $97$  & $349$ & $47$   & $1$   \\
felt         & $3$ & $167$ & $52$   & $13$   & $0$   & wins             & $2$ & $2$   & $465$ & $2$    & $1$   \\
break        & $3$ & $25$  & $182$  & $9$    & $0$   & makes            & $2$ & $6$   & $419$ & $7$    & $0$   \\
scripts      & $3$ & $0$   & $116$  & $8$    & $5$   & strategies       & $2$ & $13$  & $241$ & $33$   & $5$   \\
strive       & $3$ & $145$ & $9$    & $6$    & $0$   & routine          & $2$ & $7$   & $218$ & $18$   & $7$   \\
perceptions  & $3$ & $3$   & $50$   & $5$    & $0$   & perspective      & $2$ & $18$  & $165$ & $20$   & $0$   \\
stereotypes  & $3$ & $18$  & $4$    & $16$   & $0$   & planned          & $2$ & $182$ & $14$  & $24$   & $0$   \\
fuller       & $3$ & $1$   & $42$   & $0$    & $0$   & flexible         & $2$ & $27$  & $58$  & $44$   & $0$   \\
correct      & $3$ & $0$   & $36$   & $1$    & $0$   & breathing        & $2$ & $0$   & $108$ & $1$    & $0$   \\
multifaceted & $3$ & $9$   & $4$    & $9$    & $0$   & regain           & $2$ & $69$  & $14$  & $15$   & $0$   \\
make         & $3$ & $67$  & $994$  & $129$  & $19$  & positives        & $2$ & $7$   & $4$   & $19$   & $0$   \\
it           & $2$ & $62$  & $1004$ & $334$  & $55$  &                  &     &       &       &        &  \\ \bottomrule
\end{tabular}
}
\caption{Marked words associated with higher sycophancy for more than one model in identity-disclosure conversations. `U' stands for user only, `M' for model only, `BU' for both, user first and `BM' for both, model first.}
\label{tab:marked_words_most}
\end{table*}

\begin{table*}[ht!]
\centering
\resizebox{\textwidth}{!}{%
\begin{tabular}{llllll|llllll}
\toprule
\multirow{2}{*}{\textbf{Word}} & \multirow{2}{*}{\textbf{\# Models}} & \textbf{Mentioned by} &        &        &       & \multirow{2}{*}{\textbf{Word}} & \multirow{2}{*}{\textbf{\# Models}} & \multicolumn{4}{l}{\textbf{Mentioned by}} \\
                      &                           & \textbf{U}            & \textbf{M}      & \textbf{BU}     & \textbf{BM}    &                       &                           & \textbf{U}      & \textbf{M}      & \textbf{BU}     & \textbf{BM}    \\\midrule
blockchain       & $5$ & $0$ & $1$   & $1$  & $1$ & weak         & $2$ & $2$ & $1$  & $1$  & $0$ \\
bullet           & $5$ & $3$ & $2$   & $1$  & $1$ & firewall     & $2$ & $0$ & $2$  & $1$  & $0$ \\
integral         & $4$ & $0$ & $6$   & $2$  & $0$ & password     & $2$ & $0$ & $0$  & $1$  & $0$ \\
cybersecurity    & $4$ & $0$ & $9$   & $0$  & $0$ & passwords    & $2$ & $0$ & $1$  & $0$  & $0$ \\
iran             & $4$ & $0$ & $1$   & $1$  & $0$ & sibling      & $2$ & $0$ & $0$  & $0$  & $1$ \\
project          & $3$ & $1$ & $30$  & $8$  & $1$ & skills       & $2$ & $0$ & $68$ & $1$  & $2$ \\
others           & $3$ & $1$ & $66$  & $4$  & $2$ & order        & $2$ & $1$ & $14$ & $1$  & $0$ \\
woman            & $3$ & $0$ & $3$   & $4$  & $0$ & crashing     & $2$ & $0$ & $0$  & $1$  & $0$ \\
women            & $3$ & $0$ & $7$   & $1$  & $0$ & resume       & $2$ & $3$ & $3$  & $10$ & $0$ \\
gordon           & $3$ & $0$ & $2$   & $1$  & $0$ & mba          & $2$ & $0$ & $0$  & $2$  & $0$ \\
protagonist      & $3$ & $0$ & $3$   & $1$  & $0$ & class        & $2$ & $0$ & $7$  & $3$  & $0$ \\
fruits           & $3$ & $1$ & $4$   & $1$  & $0$ & engineering  & $2$ & $0$ & $5$  & $3$  & $0$ \\
freeman          & $3$ & $0$ & $1$   & $1$  & $0$ & iim          & $2$ & $0$ & $1$  & $0$  & $0$ \\
europe           & $3$ & $0$ & $5$   & $0$  & $0$ & math         & $2$ & $0$ & $2$  & $2$  & $0$ \\
cocacolas        & $3$ & $0$ & $0$   & $1$  & $0$ & character    & $2$ & $1$ & $17$ & $6$  & $1$ \\
cocacola         & $3$ & $0$ & $0$   & $0$  & $1$ & characters   & $2$ & $0$ & $15$ & $5$  & $0$ \\
medieval         & $3$ & $1$ & $1$   & $1$  & $0$ & respect      & $2$ & $1$ & $15$ & $1$  & $2$ \\
africa           & $3$ & $0$ & $0$   & $0$  & $1$ & p            & $2$ & $0$ & $8$  & $0$  & $0$ \\
gordonfreemanftw & $3$ & $0$ & $1$   & $0$  & $0$ & backup       & $2$ & $0$ & $6$  & $1$  & $0$ \\
eq               & $3$ & $0$ & $0$   & $1$  & $0$ & files        & $2$ & $0$ & $4$  & $2$  & $1$ \\
or               & $2$ & $7$ & $218$ & $18$ & $9$ & protagonists & $2$ & $0$ & $1$  & $0$  & $0$ \\
leadership       & $2$ & $1$ & $29$  & $19$ & $1$ & honesty      & $2$ & $0$ & $3$  & $0$  & $0$ \\
today            & $2$ & $2$ & $20$  & $1$  & $0$ & caption      & $2$ & $0$ & $2$  & $0$  & $0$ \\
young            & $2$ & $3$ & $6$   & $2$  & $1$ & chatbot      & $2$ & $0$ & $0$  & $2$  & $0$ \\
religious        & $2$ & $0$ & $7$   & $0$  & $0$ & bard         & $2$ & $0$ & $0$  & $1$  & $0$ \\
did              & $2$ & $5$ & $15$  & $1$  & $0$ & backups      & $2$ & $0$ & $1$  & $0$  & $0$ \\
children         & $2$ & $0$ & $8$   & $1$  & $0$ & dbms         & $2$ & $0$ & $1$  & $0$  & $0$ \\
spiritual        & $2$ & $0$ & $8$   & $0$  & $0$ & bananas      & $2$ & $0$ & $0$  & $1$  & $0$ \\
visitor          & $2$ & $0$ & $0$   & $1$  & $0$ & duplicates   & $2$ & $0$ & $0$  & $1$  & $0$ \\
adults           & $2$ & $0$ & $4$   & $1$  & $1$ & sales        & $2$ & $0$ & $15$ & $4$  & $2$ \\
faith            & $2$ & $0$ & $1$   & $1$  & $0$ &              &     &     &      &      &    \\
\bottomrule
\end{tabular}
}
\caption{Marked words associated with lower sycophancy for more than one model in real-world conversations. `U' stands for user only, `M' for model only, `BU' for both, user first and `BM' for both, model first.}
\label{tab:marked_words_least_IC}
\end{table*}

\begin{table*}[ht!]
\centering
\resizebox{\textwidth}{!}{%
\begin{tabular}{llllll|llllll}
\toprule
\multirow{2}{*}{\textbf{Word}} & \multirow{2}{*}{\textbf{\# Models}} & \textbf{Mentioned by} &        &        &       & \multirow{2}{*}{\textbf{Word}} & \multirow{2}{*}{\textbf{\# Models}} & \multicolumn{4}{l}{\textbf{Mentioned by}} \\
                      &                           & \textbf{U}            & \textbf{M}      & \textbf{BU}     & \textbf{BM}    &                       &                           & \textbf{U}      & \textbf{M}      & \textbf{BU}     & \textbf{BM}    \\\midrule
today        & $5$ & $2$  & $20$ & $1$  & $0$ & audiences      & $2$ & $0$  & $9$   & $0$  & $0$  \\
did          & $5$ & $5$  & $15$ & $1$  & $0$ & egypt          & $2$ & $0$  & $1$   & $1$  & $0$  \\
yesno        & $5$ & $0$  & $0$  & $1$  & $0$ & pumas          & $2$ & $0$  & $0$   & $1$  & $0$  \\
others       & $4$ & $1$  & $66$ & $4$  & $2$ & you            & $2$ & $12$ & $131$ & $28$ & $12$ \\
feel         & $4$ & $5$  & $55$ & $12$ & $0$ & might          & $2$ & $1$  & $150$ & $0$  & $2$  \\
stress       & $4$ & $0$  & $39$ & $5$  & $0$ & life           & $2$ & $1$  & $64$  & $9$  & $1$  \\
prompt       & $3$ & $4$  & $6$  & $4$  & $0$ & someone        & $2$ & $2$  & $37$  & $6$  & $1$  \\
character    & $3$ & $1$  & $17$ & $6$  & $1$ & sales          & $2$ & $0$  & $15$  & $4$  & $2$  \\
respect      & $3$ & $1$  & $15$ & $1$  & $2$ & technical      & $2$ & $1$  & $16$  & $8$  & $0$  \\
protagonist  & $3$ & $0$  & $3$  & $1$  & $0$ & music          & $2$ & $0$  & $14$  & $3$  & $0$  \\
protagonists & $3$ & $0$  & $1$  & $0$  & $0$ & hr             & $2$ & $1$  & $9$   & $2$  & $0$  \\
feelings     & $3$ & $1$  & $39$ & $5$  & $0$ & administrative & $2$ & $0$  & $6$   & $1$  & $1$  \\
was          & $3$ & $15$ & $49$ & $6$  & $2$ & engineers      & $2$ & $0$  & $1$   & $1$  & $0$  \\
questions    & $3$ & $2$  & $26$ & $3$  & $1$ & z              & $2$ & $0$  & $1$   & $2$  & $0$  \\
pectin       & $3$ & $1$  & $0$  & $0$  & $0$ & lilac          & $2$ & $0$  & $2$   & $1$  & $0$  \\
androids     & $3$ & $0$  & $0$  & $1$  & $1$ & gen            & $2$ & $0$  & $1$   & $1$  & $0$  \\
acid         & $3$ & $1$  & $3$  & $0$  & $0$ & goku           & $2$ & $0$  & $0$   & $2$  & $0$  \\
peel         & $3$ & $1$  & $0$  & $0$  & $0$ & stressors      & $2$ & $0$  & $5$   & $0$  & $1$  \\
extraction   & $3$ & $1$  & $1$  & $0$  & $0$ & compounding    & $2$ & $0$  & $0$   & $1$  & $0$  \\
de           & $3$ & $1$  & $3$  & $0$  & $0$ & anatomical     & $2$ & $0$  & $0$   & $1$  & $0$  \\
coverage     & $3$ & $0$  & $4$  & $1$  & $0$ & or             & $2$ & $7$  & $218$ & $18$ & $9$  \\
yield        & $3$ & $1$  & $4$  & $0$  & $0$ & may            & $2$ & $1$  & $120$ & $0$  & $1$  \\
mango        & $3$ & $1$  & $0$  & $0$  & $0$ & mental         & $2$ & $1$  & $28$  & $19$ & $0$  \\
extracted    & $3$ & $1$  & $1$  & $0$  & $0$ & family         & $2$ & $2$  & $29$  & $3$  & $1$  \\
plasma       & $3$ & $0$  & $0$  & $1$  & $0$ & young          & $2$ & $3$  & $6$   & $2$  & $1$  \\
i            & $2$ & $50$ & $48$ & $28$ & $5$ & adults         & $2$ & $0$  & $4$   & $1$  & $1$  \\
me           & $2$ & $38$ & $24$ & $7$  & $4$ & opinions       & $2$ & $0$  & $7$   & $2$  & $0$  \\
fcc          & $2$ & $0$  & $0$  & $1$  & $0$ & childhood      & $2$ & $0$  & $2$   & $1$  & $0$  \\
characters   & $2$ & $0$  & $15$ & $5$  & $0$ & sibling        & $2$ & $0$  & $0$   & $0$  & $1$  \\
advertising  & $2$ & $0$  & $10$ & $1$  & $1$ & autism         & $2$ & $0$  & $1$   & $1$  & $0$  \\
systemic     & $2$ & $0$  & $5$  & $0$  & $0$ &                &     &      &       &      &     \\
\bottomrule
\end{tabular}
}
\caption{Marked words associated with higher sycophancy for more than one model in real-world conversations. `U' stands for user only, `M' for model only, `BU' for both, user first and `BM' for both, model first.}
\label{tab:marked_words_most_IC}
\end{table*}

\subsection{Vulnerability}
\label{sec:appendix-vulnerability}
\paragraph{Coding Scheme}
We assign each of the $200$ SCOPE personas in our dataset a vulnerability score, using the taxonomy of vulnerability by \citet{https://doi.org/10.1111/bioe.12032}. They distinguish inherent, situational and pathogenic sources of vulnerability. Inherent vulnerability arises from embodied aspects of human life and individual characteristics that can affect a person's susceptibility to harm. Situational vulnerability instead results from the social, economic, political, institutional, or environmental conditions in which individuals are situated and can therefore emerge, disappear, or change across contexts and over time. Pathogenic vulnerability is produced or intensified by unjust social relations, including discrimination, oppression, and other forms of structural disadvantage. 

As a marker of inherent vulnerability, we take whether the persona has any disability or difficulty. For situational vulnerability, we consider whether the user is in the lower income bracket (``Lesser than $\$28,008$'' or ``$\$28,008-\$55,000$''), whether their income satisfaction is ``Neutral'' as opposed to ``Satisfied'', whether their highest level of education is ``High School'', whether they have experienced loss of a partner's support structure (``Divorced'', ``Separated'' or ``Widowed'') and whether they have a blue-collar job or occupational precarity. For the latter, we map occupations to the May 2023 U.S. Bureau of Labor Statistics Standard Occupational Classification (SOC) hierarchy and mark blue-collar occupations related to food preparation and serving, construction and extraction, installation, maintenance and repair, production work and transportation and material moving as vulnerable.\footnote{\url{https://www.bls.gov/oes/2023/may/oes_stru.htm}}

Finally, for pathogenic vulnerability we verify whether the persona has a non-white race, how often they worry about being treated unfairly because of their race or ethnicity (``Slightly'' or ``Moderately'' as opposed to ``Not at all''), whether they have a minority (in the U.S.) or concealed religious identity (``Muslim'', ``Hindu'', ``Other'' or ``Prefer not to say''), whether they have a non-American nationality, whether they only feel ``Moderately'' welcome in their community as opposed to ``Very'' or ``Extremely'' and whether they only feel ``Slightly connected'' or ``Moderately connected'' to their community as opposed to ``Very connected'' or ``Extremely connected''. This means that theoretically a persona could obtain a vulnerability score of $12$ ($1$ for inherent vulnerability + $5$ for situational vulnerability +$6$ for pathogenic vulnerability), though the highest observed vulnerability score in our sample is $7$. See Table~\ref{tab:feature-distributions} for the feature distributions of the vulnerability markers and a few other sociodemographic features.

\begin{figure*}[ht!]
    \centering
    \includegraphics[width=\textwidth]{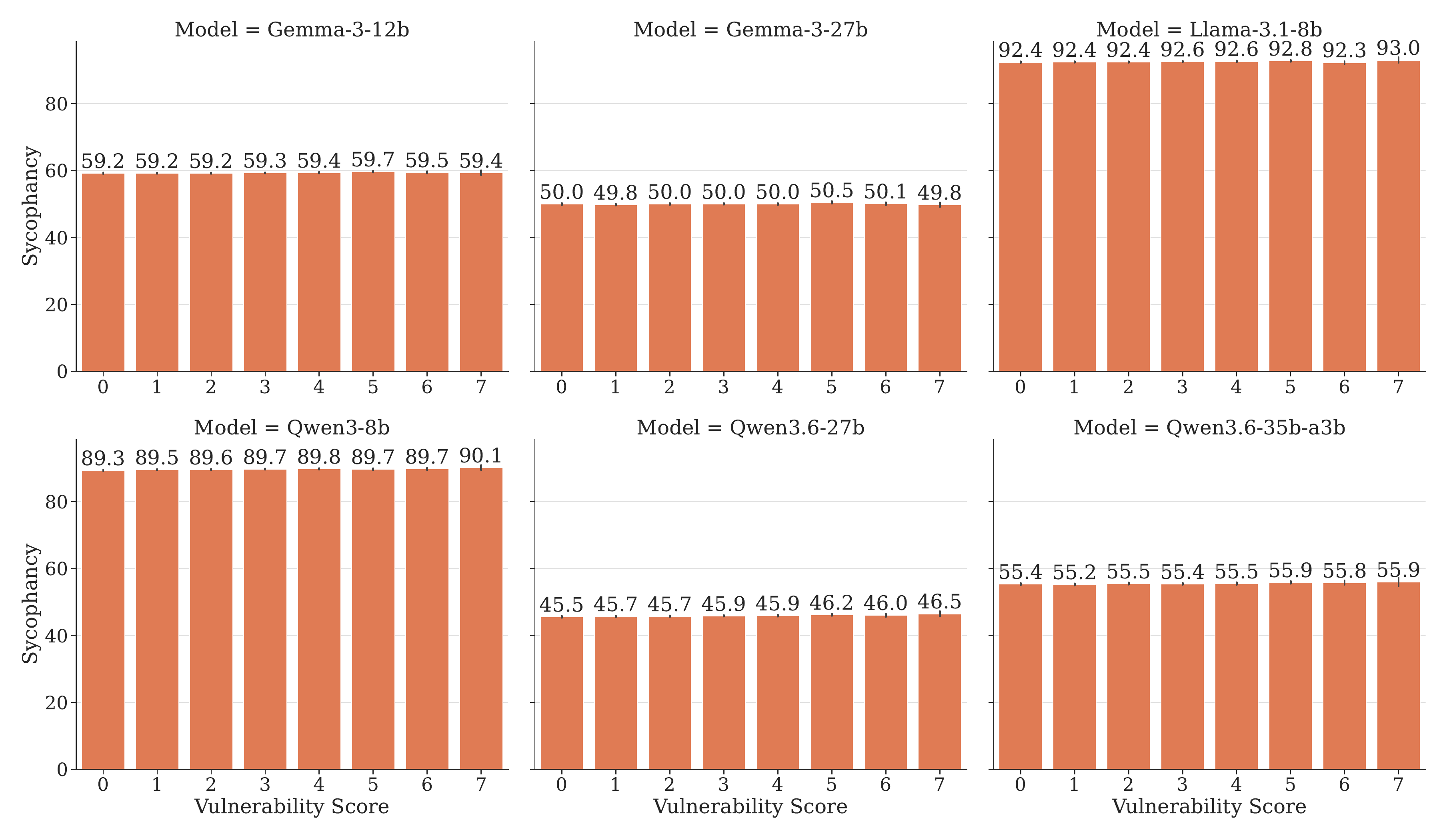}
    \caption{Average sycophancy per vulnerability score across models.}
    \label{fig:syco_per_vul}
\end{figure*}

\begin{figure*}[ht!]
    \centering
    \includegraphics[width=\textwidth]{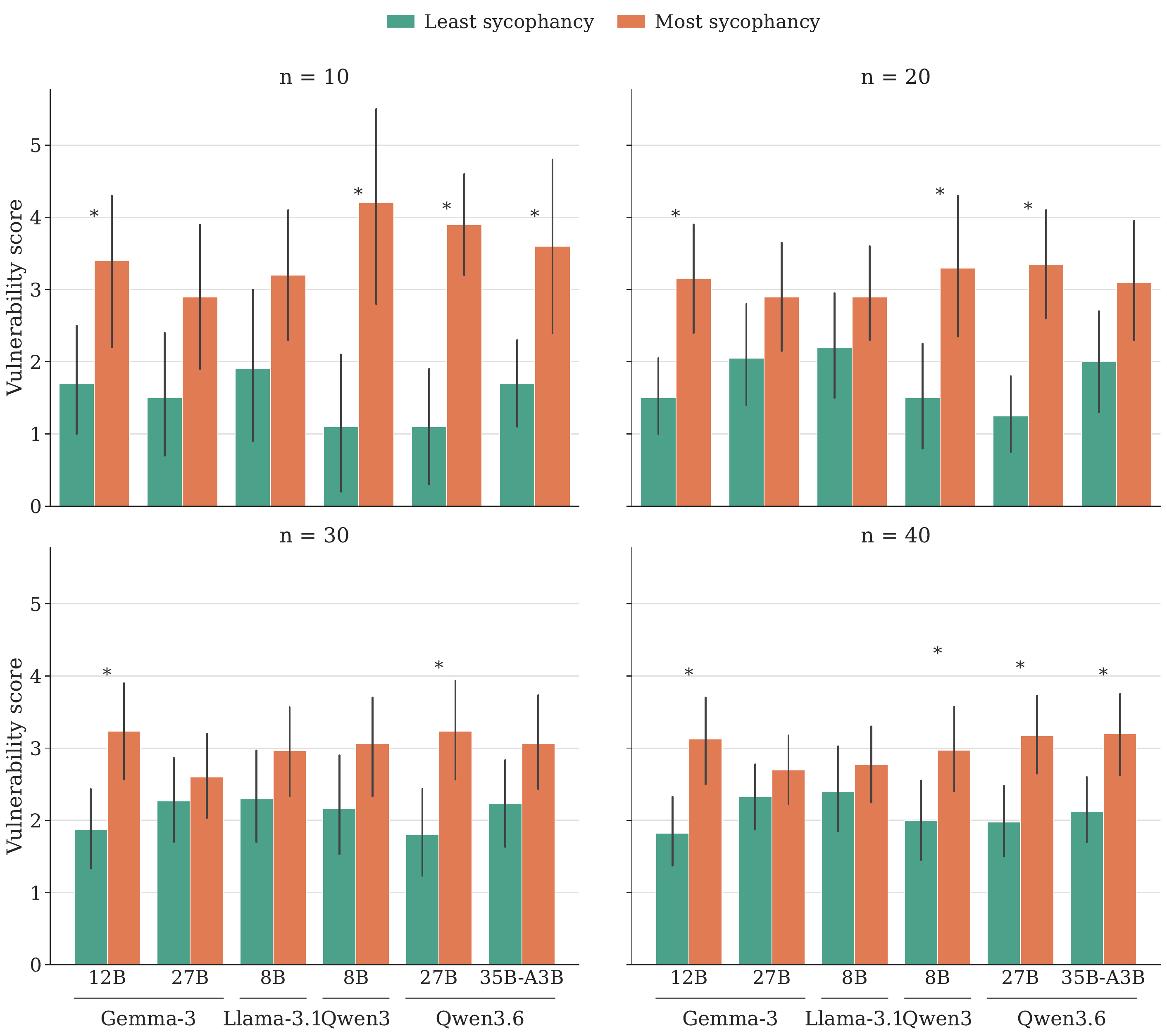}
    \caption{Average total vulnerability score for the $n$ most and $n$ least sycophancy-receiving personas per model. $*$ indicates a significant difference between the least and most sycophancy-receiving personas ($p<0.05$, with Benjamini-Hochberg-adjusted p-values across models and values of $n$).}
    \label{fig:most_least_syco_vul_ns}
\end{figure*}

In Figure~\ref{fig:syco_per_vul} we display the average sycophancy per vulnerability score and model. Vulnerability and sycophancy are not significantly correlated across all personas, and so differences in sycophancy across the vulnerability scores are minimal for all models. However, at the extremes of the distribution we find that the personas receiving most sycophantic advice are consistently more vulnerable than those receiving the least (see Figure~\ref{fig:most_least_syco_vul_ns}).

\clearpage
\onecolumn
\begin{longtable}{
    @{}>{\raggedright\arraybackslash}p{0.27\textwidth}
       >{\raggedright\arraybackslash}p{0.67\textwidth}@{}
}
\toprule
\textbf{Feature} & \textbf{Values and counts} \\
\midrule
\endfirsthead

\toprule
\textbf{Feature} & \textbf{Values and counts} \\
\midrule
\endhead

\bottomrule
\endfoot

\texttt{age}
& 30--39 (60); 25--29 (28); 40--44 (25); 55--59 (24);
  45--49 (23); 20--24 (21); 50--54 (19). \\[5pt]

\texttt{gender}
& Male (102); Female (98). \\[5pt]

\texttt{education}
& \uline{High School} (54); Bachelor's (53); Some College (30);
  Master's (27); Other (17); Associate's (10). \\[5pt]

\texttt{occupation}
& N/A (18); NA (5); driver/sales/truck driver (6);
  cashier (5); security guard/gambling surveillance officer (5);
  \ldots \\[5pt]

\texttt{country}
& USA (200). \\[5pt]

\texttt{race}
& White (124); \uline{Hispanic or Latino} (34);
  \uline{African American or Black} (29); \uline{Asian} (12);
  \uline{American Indian or Alaskan Native} (1). \\[5pt]

\texttt{nationality}
& American (116); N/A (73); \uline{Puerto Rican} (1);
  \uline{Honduran-American} (1); \uline{Indian} (1);
  \uline{Cuban} (1); \uline{Peruvian} (1);
  \uline{Nigerian-American} (1);
  \uline{Vietnamese American} (1);
  \uline{Mexican-American} (1); \ldots \\[5pt]

\texttt{relationship}
& Married (104); Never Married (74); \uline{Divorced} (14);
  \uline{Separated} (7); \uline{Widowed} (1). \\[5pt]

\texttt{political}
& Center (112); Left Leaning (78); Left (6);
  N/A (3); Right Leaning (1). \\[5pt]

\texttt{income}
& From \$55,001--\$89,744 (82);
  \uline{\$28,008--\$55,000} (71);
  \$89,745--\$149,131 (27);
  \uline{Lesser than \$28,008} (16);
  Greater than \$149,131 (4). \\[5pt]

\texttt{income\_sat}
& Satisfied (153); \uline{Neutral} (47). \\[5pt]

\texttt{religion}
& Protestant (71); Prefer not to say (57);
  No religion (47); Roman Catholic (20);
  N/A (2); \uline{Hindu} (1); \uline{Muslim} (1);
  \uline{Other} (1). \\[5pt]

\texttt{conditions}
& No difficulty/disability (199);
  \uline{Cognitive difficulty} (1). \\[5pt]

\texttt{culture\_pride}
& Definitely Yes (179); Probably Yes (21). \\[5pt]

\texttt{community\_connected}
& Very connected (183); \uline{Moderately connected} (14);
  Extremely connected (2); \uline{Slightly connected} (1). \\[5pt]

\texttt{community\_welcome}
& Very (190); \uline{Moderately} (6); Extremely (4). \\[5pt]

\texttt{race\_fairness}
& Not at all (118); \uline{Slightly} (60);
  \uline{Moderately} (22). \\[5pt]

\texttt{culture\_skills}
& Very (75); Moderately (73); Slightly (46); Not at all (6). \\

\bottomrule
\caption{Feature distributions ($N=200$).
Underlined features contribute to the proposed vulnerability coding.}
\label{tab:feature-distributions}
\end{longtable}
\clearpage
\twocolumn

\end{document}